\documentclass{article} 
\usepackage{iclr2027_conference,times}
\usepackage[most]{tcolorbox}

\usepackage{hyperref}
\usepackage{url}
\usepackage{graphicx}
\usepackage{wrapfig}
\usepackage{xcolor}
\usepackage{booktabs,tabularx}
\usepackage{amssymb}

\usepackage{enumitem}
\usepackage{tikz}
\usepackage{xcolor}

\usepackage{xcolor}
\usepackage{soul}
\sethlcolor{yellow}

\definecolor{circleblue}{RGB}{44,78,128}
\definecolor{circlefill}{RGB}{220,232,246}

\newcommand{\circlednum}[1]{%
    \tikz[baseline=(char.base)]{
        \node[
            circle,
            draw=circleblue,
            fill=circlefill,
            text=circleblue,
            line width=0.5pt,
            inner sep=0pt,
            minimum width=1.55em,
            minimum height=1.55em,
            font=\bfseries\small
        ] (char) {#1};
    }%
}

\usepackage[most]{tcolorbox}
\usepackage{xcolor}

\usepackage{amsmath,amsfonts,bm}

\def\eqref#1{equation~\ref{#1}}

\def\1{\bm{1}}

\DeclareMathAlphabet{\mathsfit}{\encodingdefault}{\sfdefault}{m}{sl}
\SetMathAlphabet{\mathsfit}{bold}{\encodingdefault}{\sfdefault}{bx}{n}

\title{From Global to Dense Representational Convergence: Shared Semantic Geometry Simplifies Vision-Language Connection}

\author{Giordano Cicchetti, Eleonora Grassucci, Danilo Comminiello \\ 
Dept. of Information Engineering, Electronics, and Telecomm., Sapienza University of Rome, Italy\\
\texttt{\{name.surname\}@uniroma1.it}
}

\iclrfinalcopy 
\begin{document}

\maketitle

\begin{abstract}

Recent work on representational convergence suggests that independently trained vision and language models can develop similar semantic geometries despite differing modalities and training objectives. Existing studies, however, have mainly examined global image and sentence embeddings. In this paper, we ask whether this convergence also emerges in the dense patch representations of vision transformers. 
Using images with detailed pixel annotations, we capture how a broad range of concepts is organized in the dense vision space and compare this structure with the corresponding text representations. Interestingly, we find substantial alignment at this level as well, with consistently stronger alignment for larger and more recent vision and language models. 
Furthermore, we learn linear mappings between the vision and text representation spaces to exploit the consequences of this compatibility.
Better-aligned spaces are easier to connect: their mappings are more accurate, require fewer training concepts, and perform better in downstream tasks.
Specifically, stronger intrinsic alignment is associated with greater generalization to held-out categories in cross-modal retrieval, higher mIoU in text-guided semantic segmentation, and higher scores in zero-shot image captioning.
Altogether, these findings extend evidence of representational convergence from global embeddings to spatially grounded concepts and link intrinsic alignment to easier cross-modal mapping and better downstream performance.

\end{abstract}

\section{Introduction}
Modern foundation models learn rich representations from very different sources of information. Vision models learn from images, while language models and text encoders learn from linguistic data. Despite these differences, both modalities describe many of the same concepts and structures in the world. Traditionally, connecting them has required explicit cross-modal supervision. Models such as CLIP \citep{radford2021clip}, for example, learn compatible visual and textual representations from large collections of paired images and captions.

Recent work suggests, however, that part of this compatibility may emerge even when vision and language models are trained independently. \citet{maniparambil2024visionlanguage} showed that unimodal vision and language encoders can develop similar representational structures, while the Platonic Representation Hypothesis \citep{huh2024platonic} proposed a broader principle: as models become more capable, their representations may increasingly converge toward compatible descriptions of the same underlying data. Subsequent work has explored how far this global compatibility can be exploited, including correspondence without paired data \citep{schnaus2025blindmatch} and lightweight adaptation between pretrained unimodal models \citep{zhang2025sail}.

A common feature of these studies is that they consider images primarily through \emph{global representations}. An image is represented by a single vector, obtained for example from the $\textit{CLS}$ token or by globally pooling spatial features, and its geometry is compared with representations produced by language models. Yet an image is not a single semantic entity: it is a composition of objects, materials, regions, and backgrounds, each represented at different spatial locations. If representational convergence reflects models discovering common semantic structure, it is therefore natural to ask whether this phenomenon extends beyond holistic image representations and also emerges \emph{within} the image.

This question is particularly meaningful for vision transformers \citep{dosovitskiy2021vit}, whose representations are naturally decomposed into spatially organized patch tokens along with global embeddings. Importantly, these local representations are not merely spatial: self-supervised vision models have shown that they can develop rich semantic structure even without language supervision. DINO \citep{caron2021dino}, for example, revealed the emergence of semantic regions and object boundaries in transformer features, while DINOv2 \citep{oquab2023dinov2} and DINOv3 \citep{simeoni2025dinov3} further strengthened the quality of dense visual representations. This raises a natural question: if semantic organization already emerges locally within vision models, does its structure also resemble the one learned independently from language?

Motivated by this question, we propose to shift the semantic unit at which representational convergence is studied. Instead of comparing one representation per image with one per caption, we compare representations associated with \emph{localized semantic categories}. This allows us to study whether independently trained vision and language models organize concepts similarly not only at the level of complete scenes, but also at the level of their spatial components.

\begin{figure*}[t]
    \centering
    \includegraphics[width=0.95\linewidth]{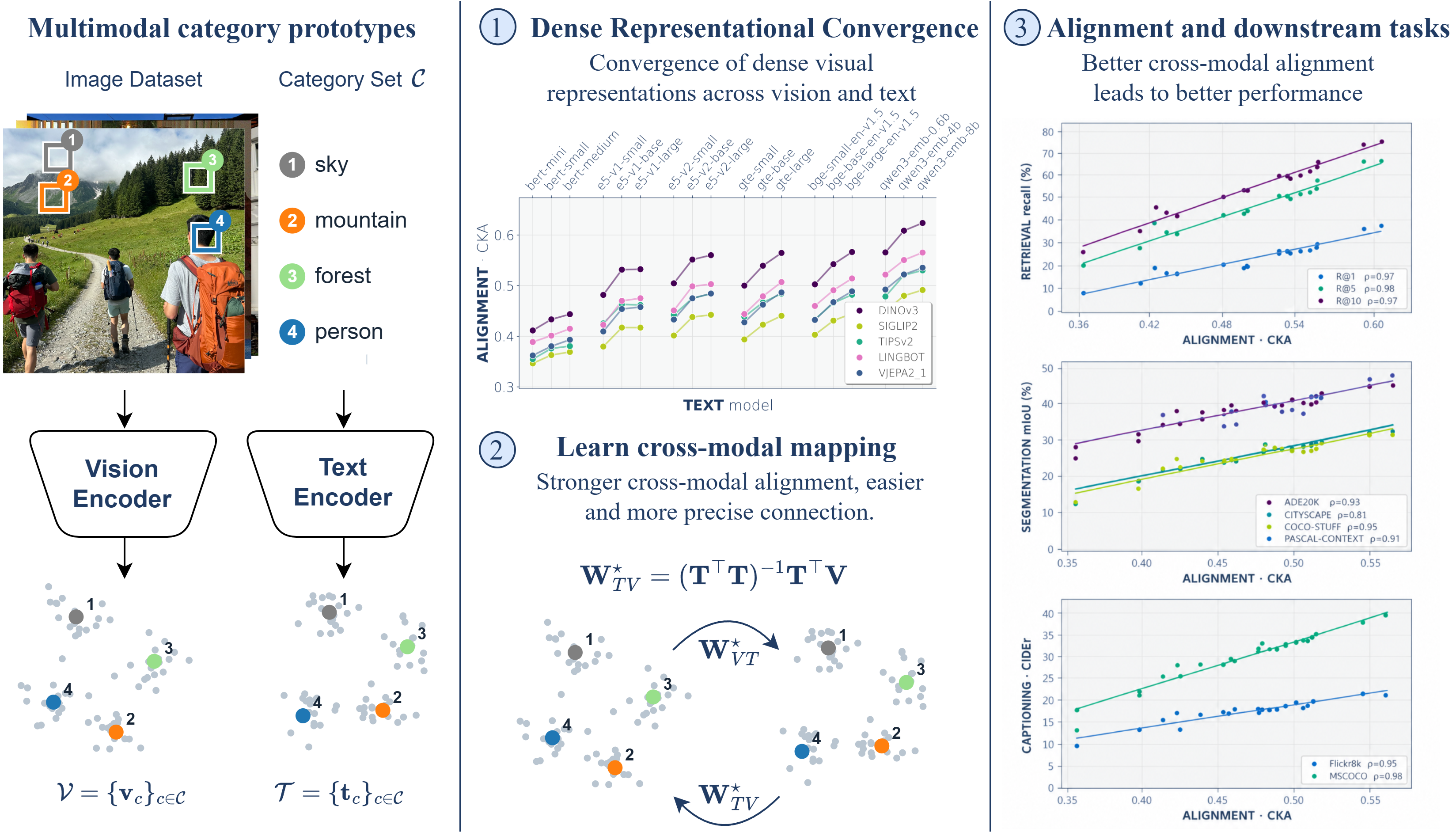}
    \vspace{-8pt}
    \caption{We study representational convergence between dense visual features and text embeddings. Alignment increases with newer and larger models and is associated with easier cross-modal mapping and better downstream vision-language performance.}
    \label{fig:fig_one}
    \vspace{-10pt}
\end{figure*}

Based on these premises, we organize our work around three main questions::
\label{sec:intr_section}

\begin{enumerate}[
    label=\protect\circlednum{\arabic*},
    leftmargin=2.5em,
    labelsep=0.8em,
    itemsep=0.1em,
    topsep=0.1em
]

    \item \textbf{\emph{Does representational convergence extend from global to dense visual representations?}}
    
    Independently trained vision and text models exhibit substantial
    alignment in how they organize spatially-grounded semantic concepts. This
    alignment increases consistently with model size and across newer generations
    of both vision and text models.
    
    \item \textbf{\emph{Does stronger intrinsic alignment make independently learned
    representation spaces easier to connect?}}

    Representation spaces with stronger intrinsic alignment can be
    connected more accurately and with less supervision. Across model pairs,
    stronger initial alignment is associated with better cross-modal retrieval on held-out concepts and reduces the number of paired categories required to learn an effective mapping.
    \item \textbf{\emph{Does alignment predict performance on tasks that
    require vision and text to work together?}}

    Better-aligned encoder pairs consistently perform better in both
    text-guided semantic segmentation and zero-shot image captioning.

\end{enumerate}
\section{Related Work}

\textbf{Emergent Alignment and Connecting Independently Trained Models.}
Recent work asks whether independently trained models converge toward compatible semantic representations. \citet{maniparambil2024visionlanguage} found substantial similarity between unimodal vision and language encoders, while \citet{li2024shareconcepts} reported partially isomorphic concept structure across model families. The Platonic Representation Hypothesis \citep{huh2024platonic} generalizes these observations, proposing that stronger models increasingly converge toward a shared description of the world. Subsequent work studies where this agreement emerges across layers \citep{he2025seeing}, whether correspondences can be recovered without paired data \citep{schnaus2025blindmatch}, and how such spaces can be connected through linear maps \citep{merullo2023linearly}, graph-based matching \citep{maniparambil2024visionlanguage,schnaus2025blindmatch}, or lightweight projectors with limited paired supervision \citep{zhang2025sail,maniparambil2025frozen}. These methods substantially differ from jointly-trained and aligned encoders and sparse autoencoder-based approaches that try to connect concepts with global representations \cite{vlsae_neurips2025} or patches \cite{lim2025sparse}. Other approaches use nonlinear objectives or combine paired supervision with unpaired distributional alignment \citep{roschmann2026sotalign}. At the same time, estimates of intrinsic alignment can depend on the metric, sample scale, and pairing assumptions \citep{groger2026revisiting,koepke2026back}.

\textbf{Local Semantics in Self-Supervised Vision Transformers.} Vision Transformers \citep{dosovitskiy2021vit} preserve spatial information through patch tokens, and self-supervised training can give these representations strong local semantics. DINO reveals object regions and boundaries without language supervision \citep{caron2021dino}, while its features support object-part localization, co-segmentation, and semantic correspondence \citep{amir2021densevit}. DINOv2 \citep{oquab2023dinov2} and DINOv3 \citep{simeoni2025dinov3} further improve dense representations, alongside alternative objectives based on masked reconstruction \citep{he2022mae} and latent prediction \citep{assran2023ijepa}.

\textbf{Language-Guided Open-Vocabulary Semantic Segmentation.} Open-vocabulary segmentation transfers vision-language knowledge to dense prediction. DenseCLIP \citep{rao2022denseclip}, MaskCLIP \citep{zhou2022maskclip}, and GroupViT \citep{xu2022groupvit} adapt image-text pretraining to local features, while OVSeg \citep{liang2023ovseg}, SAN \citep{xu2023san}, ODISE \citep{xu2023odise}, and CAT-Seg \citep{cho2024catseg} introduce specialized segmentation mechanisms. Other methods improve region-text correspondence through self-distillation \citep{wu2023clipself}, diffusion-based prototypes \citep{barsellotti2024freeda}, or self-supervised spatial priors \citep{lan2024proxyclip}. Closest to our setting, Fusioner combines frozen unimodal encoders \citep{ma2022frozen}, dino.txt aligns language with frozen DINOv2 at image and pixel levels \citep{jose2025dinotxt}, and Talk2DINO maps CLIP text embeddings to selected DINOv2 patches \citep{barsellotti2025talk2dino}.

\paragraph{Image Captioning.}
Image captioning increasingly relies on general-purpose vision-language
models (VLMs). BLIP unifies visual understanding and generation through
caption bootstrapping \citep{li2022blip}, while BLIP-2 connects frozen
image encoders and large language models through a trainable Querying
Transformer \citep{li2023blip2}. Modern open-source VLMs, such as
Qwen3-VL or InternVL3 \citep{bai2025qwen3,zhu2025internvl3},
project visual features into language-model inputs and generate text
autoregressively, supported by multimodal pretraining and instruction
tuning.

\begin{figure*}[t]
    \centering
    \includegraphics[width=\linewidth]{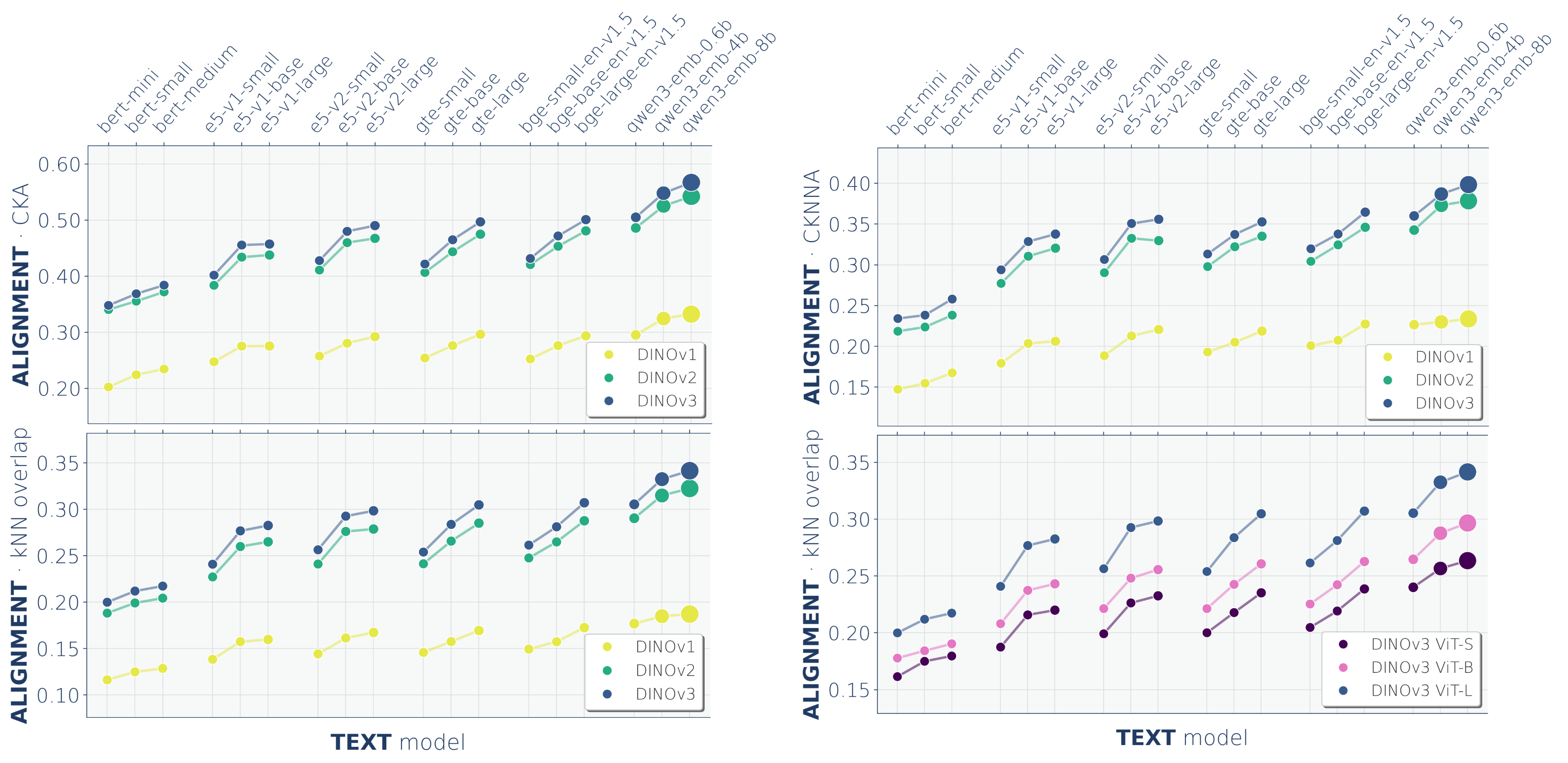}
    \caption{CKA, $k$-NN overlap, and CKNNA between DINOv1, DINOv2, and DINOv3 and different text encoders. The bottom-right panel shows $k$-NN overlap across DINOv3 scales (ViT-S, ViT-B, and ViT-L).}
    \label{fig:alignment}
\end{figure*}

\section{Method}

This section describes how we propose to tackle the research questions introduced above.
We first assess the presence of dense representational convergence. Then, we exploit the growing alignment to better link independently trained vision and text spaces. Finally, we show how such learned mappings have strong positive correlation with downstream performance.

\subsection{Category Prototypes and Alignment Metrics}
\label{sec:dense_convergence}

To study dense representational convergence, we first construct visual and
textual prototypes for a shared semantic vocabulary $\mathcal{C}$.

\paragraph{Visual prototypes.}
For each image in a collection of semantic segmentation datasets, we extract spatial patch features
$\mathbf{v}_p\in\mathbb{R}^{d_V}$ from the final block of a frozen vision
transformer $f_V$, discarding non-spatial tokens. Each feature is normalized
to unit $\ell_2$ norm:
$\tilde{\mathbf{v}}_p=\mathbf{v}_p/\|\mathbf{v}_p\|_2$.

Using pixel-level annotations, we retain patches for which a single semantic
label covers at least a fraction $\tau$ of their pixels. We group the
normalized features by label across all images and datasets, yielding $\mathcal{P}_c$ for each category $c \in \mathcal{C}$.
This collection contains the normalized patch features retained for
the category across all images and datasets. Its cardinality
$|\mathcal{P}_c|$
is the total number of retained patches used to compute the category
average.
Their mean is
\begin{equation}
\mathbf{v}_c
=
\frac{1}{|\mathcal{P}_c|}
\sum_{\tilde{\mathbf{v}}_p\in\mathcal{P}_c}
\tilde{\mathbf{v}}_p.
\end{equation}
Finally, we normalize each mean as
$\tilde{\mathbf{v}}_c=\mathbf{v}_c/\|\mathbf{v}_c\|_2$,
forming the visual prototype set
$\mathcal{V}=\{\tilde{\mathbf{v}}_c\}_{c\in\mathcal{C}}$.

\paragraph{Text prototypes.}
For each category $c\in\mathcal{C}$, we construct $K$ prompts
$q_1(c),\ldots,q_K(c)$ containing its class name. A frozen text encoder
$f_T$ maps each prompt to an embedding
$\mathbf{t}_{c,k}\in\mathbb{R}^{d_T}$ using its associated pooling strategy.
We normalize each embedding to unit $\ell_2$ norm:
$\tilde{\mathbf{t}}_{c,k}=\mathbf{t}_{c,k}/\|\mathbf{t}_{c,k}\|_2$.
Their mean is
\begin{equation}
\mathbf{t}_c
=
\frac{1}{K}\sum_{k=1}^{K}\tilde{\mathbf{t}}_{c,k}.
\end{equation}
Finally, we normalize each mean as
$\tilde{\mathbf{t}}_c=\mathbf{t}_c/\|\mathbf{t}_c\|_2$,
forming the textual prototype set
$\mathcal{T}=\{\tilde{\mathbf{t}}_c\}_{c\in\mathcal{C}}$.

The visual and textual prototypes share category identities but remain in their original representation spaces. Figure~\ref{fig:fig_one} illustrates their construction, from image patches and textual prompts to the corresponding semantic prototypes.

\paragraph{Alignment metrics.}
\label{sec:metrics}
We compare latent spaces produced by different text and visual encoders using three complementary alignment metrics:

\begin{itemize}
\item \textbf{Centered Kernel Alignment (CKA)}
measures global agreement between the pairwise similarity structures of two representation spaces \citep{kornblith2019similarity}.
We use CKA with a linear kernel, computed directly from the centered representations.
\item \textbf{$k$-nearest-neighbor overlap}
measures local structural agreement between two spaces as the
average fraction of neighboring categories shared by corresponding prototypes. Neighbors are selected independently in each space using cosine similarity, excluding the query category itself.

\item \textbf{Centered Kernel Nearest-Neighbor Alignment (CKNNA)}
measures local geometric agreement by combining neighborhood
consistency with centered similarity values within shared
neighborhoods \citep{huh2024platonic}. Unlike CKA, which captures
global representational similarity, CKNNA focuses on the agreement of local structure around corresponding prototypes. Unlike $k$-NN overlap, which considers only the identities of shared neighbors, CKNNA additionally accounts for their centered similarity values.
\end{itemize}

Formal definitions are provided in
Appendix~\ref{sec:metrics_appendix}.
We define intrinsic alignment as the agreement between the inter-category similarity structures of visual and textual prototypes before learning any cross-modal mapping, measured using linear CKA, $k$-NN overlap, and CKNNA in the frozen encoders original representation spaces.

\subsection{Learning Cross-Modal Mappings}
\label{sec:mapping}

Stronger intrinsic alignment can make independently learned spaces easier
to connect. In an idealized setting, consider paired, zero-mean
representations $\mathbf{Q}_T,\mathbf{Q}_V\in\mathbb{R}^{n\times r}$ of equal
rank, whitened so that
$\mathbf{Q}_T^\top\mathbf{Q}_T=\mathbf{Q}_V^\top\mathbf{Q}_V=\mathbf{I}_r$.
Their minimum normalized linear reconstruction error satisfies
\begin{equation}
\mathcal{E}_{T\rightarrow V}^{\star}
=
\frac{\min_{\mathbf{W}}\|\mathbf{Q}_T\mathbf{W}-\mathbf{Q}_V\|_F^2}
     {\|\mathbf{Q}_V\|_F^2}
=
1-\operatorname{CKA}(\mathbf{Q}_T,\mathbf{Q}_V).
\label{eq:alignment_reconstruction}
\end{equation}
Thus, under these assumptions, higher alignment implies lower optimal
reconstruction error, with exact recovery at CKA equal to one. The full
derivation is given in Appendix~\ref{app:alignment_mapping},
building on connections between representational similarity and linear
recoverability \citep{kornblith2019similarity,pmlr-v285-williams24a}.

\paragraph{Mapping semantic prototypes.}
Our visual and textual representation spaces may differ in dimensionality and rank, and we do not whiten their embeddings. Yet, our convergence analysis reveals increasingly higher CKA for larger and more recent models. This naturally raises the question of whether stronger intrinsic alignment also makes the two spaces easier to connect.

\begin{figure*}[t]
    \centering
    \includegraphics[width=\linewidth]{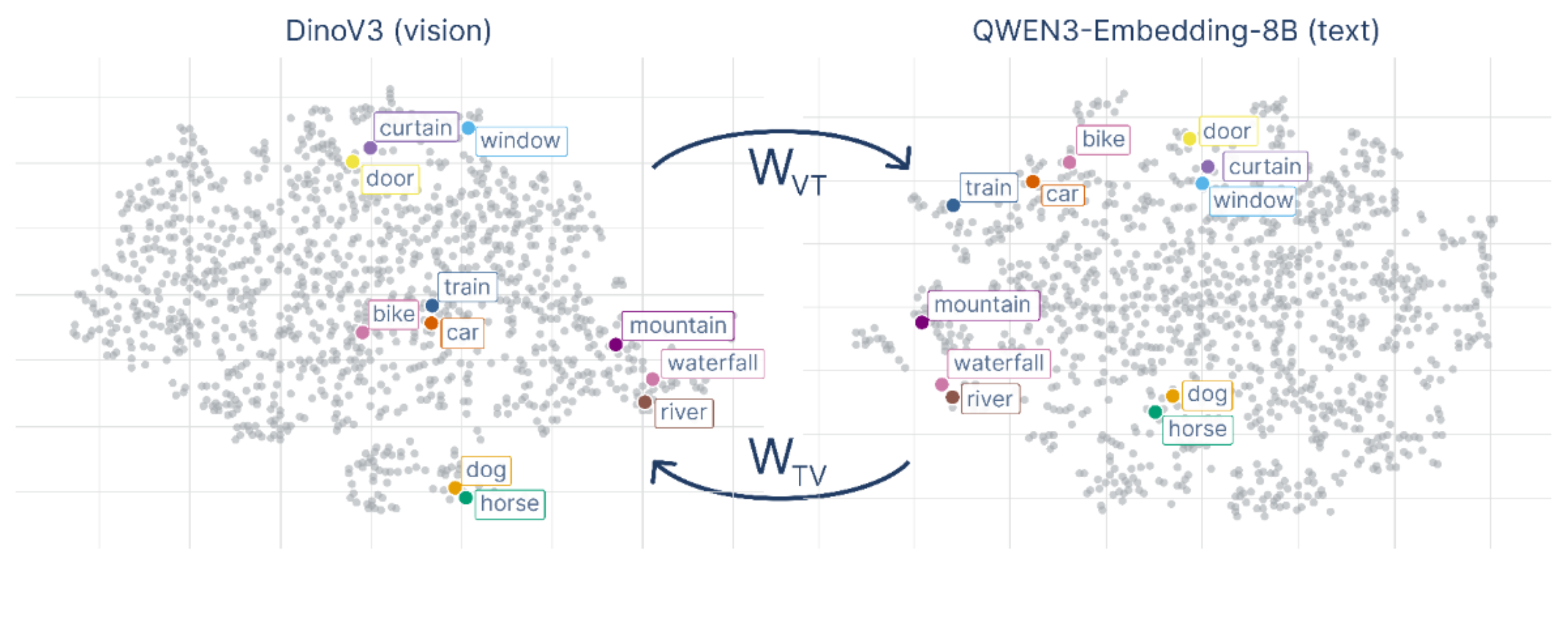}
    \vspace{-30pt}
    \caption{
    Visual prototypes from DINOv3 (left) and text prototypes from Qwen3-Embedding-8B (right). Similar categories cluster together in both spaces, suggesting compatible semantic structure that facilitates cross-modal mapping.
    }
    \label{fig:linear_mapping}
\end{figure*}

Let us formally define the mapping procedure. For a training vocabulary $\mathcal{C}_{\mathrm{map}}\subseteq\mathcal{C}$
of size $n_{\mathrm{map}}$, let
$\mathbf{T}_{\mathrm{map}}\in\mathbb{R}^{n_{\mathrm{map}}\times d_T}$ and
$\mathbf{V}_{\mathrm{map}}\in\mathbb{R}^{n_{\mathrm{map}}\times d_V}$
be the input matrices to the fit, with corresponding rows indexed by
concept. We fit a text-to-vision map
$\mathbf{W}_{T\rightarrow V}\in\mathbb{R}^{d_T\times d_V}$
by ordinary least squares:
\begin{equation}
\min_\mathbf{W}
\left\|
\mathbf{T}_{\mathrm{map}}\mathbf{W}-\mathbf{V}_{\mathrm{map}}
\right\|_F^2.
\end{equation}
The minimum-Frobenius-norm solution is
\begin{equation}
\mathbf{W}_{T\rightarrow V}^{\star}
=
\mathbf{T}_{\mathrm{map}}^\dagger\mathbf{V}_{\mathrm{map}},
\end{equation}
where ${}^\dagger$ denotes the Moore-Penrose pseudoinverse.
This solution exists for any rank. When
$T_{\mathrm{map}}$ has full column rank, it reduces to
\begin{equation}
\mathbf{W}_{T\rightarrow V}^{\star}
=
\left(
\mathbf{T}_{\mathrm{map}}^\top\mathbf{T}_{\mathrm{map}}
\right)^{-1}
\mathbf{T}_{\mathrm{map}}^\top\mathbf{V}_{\mathrm{map}}.
\end{equation}
The same procedure has been applied for vision-to-text mapping $\textbf{W}^\star_{V\rightarrow T}$, as illustrated in Fig~\ref{fig:linear_mapping}.

\subsection{Alignment and Downstream Tasks}
\label{sec:downstream}

After mapping the two representation spaces, we verify whether intrinsic alignment between text and vision models
predicts performance on tasks requiring cross-modal cooperation: retrieval,
semantic segmentation, and captioning.

\paragraph{Cross-modal concept retrieval.} Cross-modal retrieval is a direct proxy task for testing the quality of learned mapping: successful retrieval requires preserving concept identity, locally and globally, across modalities. 
We fit the mappings on $\mathcal{C}_{\mathrm{map}}$ and retain a disjoint
concept set $\mathcal{C}_{\mathrm{test}}$ for testing. For each held-out
concept $c \in \mathcal{C}_{\mathrm{test}}$, let $\mathbf{t}_c$ and
$\mathbf{v}_c$ denote the prototype inputs prepared according
to Sec.~\ref{sec:dense_convergence}. We project them into the opposite
modality using the learned mappings:
\begin{equation}
\mathbf{q}_c^{T\rightarrow V}
=\mathbf{W}_{T\rightarrow V}^{\top}\mathbf{t}_c,
\qquad
\mathbf{q}_c^{V\rightarrow T}
=\mathbf{W}_{V\rightarrow T}^{\top}\mathbf{v}_c.
\label{eq:practical_projection}
\end{equation}
These projected representations are used to retrieve the corresponding
held-out concepts in the other modality.

\paragraph{Text-guided semantic segmentation.} This task tests whether alignment between category prototypes translates into accurate spatial predictions. This requires mapped textual concepts to discriminate visual content at individual image
locations. We learn a text-to-vision mapping from the complete concept vocabulary.
For each target category $c\in\mathcal{C}_{\mathrm{seg}}$, we project its
textual prototype into the visual feature space, obtaining $\mathbf{z}_c$
as specified in Eq.~\ref{eq:practical_projection}. We normalize it to form
a classifier and score each normalized patch feature $\tilde{\mathbf{v}}_p$:
\begin{equation}
\tilde{\mathbf{v}}_c
=
\frac{\mathbf{z}_c}{\|\mathbf{z}_c\|_2},
\qquad
s_{p,c}
=
\tilde{\mathbf{v}}_p^{\top}\tilde{\mathbf{v}}_c,
\qquad
c\in\mathcal{C}_{\mathrm{seg}}.
\label{eq:vctilde}
\end{equation}
Let $\mathbf{S}_c=(s_{p,c})_g$ be the score map for category $c$ on the patch
grid $g$, and let $\mathcal{B}$ denote bilinear upsampling to the original image
resolution. The predicted label at pixel $x$ is
\begin{equation}
\hat{y}_x
=\operatorname*{arg\,max}_{c\in\mathcal{C}_{\mathrm{seg}}}
\bigl[\mathcal{B}(\mathbf{S}_c)\bigr]_x
\end{equation}
We evaluate the resulting masks using mean Intersection-over-Union (mIoU).
No segmentation decoder or additional task-specific parameters are learned.

\paragraph{Zero-shot image captioning.}
Finally, we test whether the visual semantics transferred by the mapping can support coherent natural-language descriptions through the captioning task. 

We group the normalized patch features of an image $\mathbf{I}$ into $k$ clusters
using $k$-means algorithm. Let $\mathcal{P}_k$ contain the patch indices in cluster $k$-th, with
$n_k=|\mathcal{P}_k|$. We compute its normalized mean feature and assign
the nearest mapped textual category from the complete vocabulary:
\begin{equation}
\tilde{\mathbf{v}}_k
=\frac{\sum_{p\in\mathcal{P}_k}\tilde{\mathbf{v}}_p}
{\left\|\sum_{p\in\mathcal{P}_k}\tilde{\mathbf{v}}_p\right\|_2},
\qquad
c^\star_k
=
\operatorname*{arg\,max}_{c\in\mathcal{C}}
\tilde{\mathbf{v}}_k^{\top}\tilde{\mathbf{v}}_c,
\end{equation}

where $\tilde{\mathbf{v}}_k$ is the centroid of cluster $k$, $\tilde{\mathbf{v}}_c$ is defined in Eq.\ref{eq:vctilde}, and $c^\star_k$ is the category assigned to the $k$-th cluster.
The matching score is $a_k=\tilde{\mathbf{v}}_k^\top\tilde{\mathbf{v}}_{c^\star_k}$.
Once we know all the cluster information, our goal is to push it blindly into a language model to finally generate the dense caption of the original image. 
Therefore, for each predicted category, we extract a textual summary that records the number of assigned clusters, the number of patches in each cluster, and their matching scores. Then, the frozen language model can generate one caption from this summary alone, without access to the image, visual features, or spatial coordinates.
Since the language model receives only a semantic summary built from dense visual features, caption quality probes the usefulness of the information provided by this connection.

\section{Experimental results}

\subsection{Semantic Prototype\\Construction}
\label{sec:prototype_construction}

\begin{wraptable}{r}{0.55\textwidth}
    \centering
    \vspace{-80pt}
    \caption{Semantic segmentation datasets used for prototype construction, with splits, image counts, category counts, and retained patches. }
    \label{tab:semantic_datasets}
    \small
    \setlength{\tabcolsep}{5pt}
    \resizebox{\linewidth}{!}{
    \begin{tabular}{lrrrr}
        \toprule
        Dataset & Split & Images
        & Categories
        & Patch Extracted \\
        \midrule

        COCO-Object &
        train2017
        & 118,287
        & 80
        & $\sim$24.7M \\

        COCO-Stuff &
        train2017
        & 118,287
        & 171
        & $\sim$104.9M \\

        Cityscapes &
        train &
        2,975
        & 19
        & $\sim$19.6M  \\

        SUN
        & 2012-train
        & 16,873
        & 2,552
        & $\sim$55.2M  \\

        PascalContext &
        train
        & 4,998
        & 392
        & $\sim$6.2M \\

        ADE20K
        & train
        & 25,574
        & 3,206
        & $\sim$121.2M \\

        PASCAL VOC2012
        & trainval
        & 2,913
        & 20
        & $\sim$0.4M \\
        \midrule

        Total 
        & -
        & 171,620*
        & 3,440**
        & $\sim$332.4M \\
        
        \bottomrule
        \label{tab:datasets}
    \end{tabular}}
    \small* COCO-Object and COCO-Stuff share the same dataset \\
    **3,440 after category merging and vocabulary filtering.
    
\end{wraptable}
\textbf{Visual prototypes.} We construct $3{,}440$ semantic prototypes from ADE20K
\citep{zhou2017ade20k}, MS COCO 2017 \citep{lin2014coco},
COCO-Stuff 164K \citep{caesar2018cocostuff}, Cityscapes
\citep{cordts2016cityscapes}, PASCAL-Context
\citep{mottaghi2014context}, PASCAL VOC 2012
\citep{everingham2010pascal}, and SUN2012 \citep{xiao2010sun}. Table~\ref{tab:datasets} summarizes the number of images, annotated regions, and semantic categories contributed by each dataset.
Images are processed at their native resolution, without resizing, in order to preserve the original spatial information and avoid merging small semantic regions. For the main analysis, we extract final-block spatial tokens from frozen DINO, DINOv2, and DINOv3 ViT-L models at native image resolution, retaining patches with at least $75\%$ single-class coverage ($\tau=0.75$). Unit-normalized features are averaged and normalized within each category.
Across all datasets, this procedure  yields approximately $332.4$M retained patches aggregated in $3440$ visual prototypes.
Additional statistics and aggregation details appear in Appendix~\ref{sec:prototype_appendix}.

\textbf{Text prototypes.}
We evaluate BERT, E5, GTE, BGE, and Qwen3-Embedding families across
model scales using the same vocabulary and $K=14$ fixed prompts
per category. Each encoder uses its recommended input formatting
and pooling strategy. Prompt embeddings are individually
unit-normalized, averaged, and normalized again, as in
Sec.~\ref{sec:dense_convergence}.
Checkpoint details and prompt templates are provided in
Appendix~\ref{sec:text_prototype_appendix}.

\subsection{Dense Representational Convergence}
\label{sec:convergence_results}

We compare independently learned dense visual and textual concept spaces using linear CKA, $k$-NN overlap, and CKNNA. All model pairs are evaluated on the same $1{,}024$ categories with the largest number of retained patches, matching the evaluation scale of \citet{huh2024platonic}. Neighborhood-based metrics use cosine similarity with $k=10$. Figure~\ref{fig:alignment} compares DINO, DINOv2, and DINOv3 with ViT-L backbones, as well as DINOv3 with ViT-S, ViT-B, and ViT-L backbones, against text embedding models from multiple families.
\\ Alignment generally strengthens across successive DINO generations and with increasing model scale in both modalities. The consistent trends observed across CKA, $k$-NN overlap, and CKNNA indicate that this increase in alignment encompasses both global concept geometry and local semantic neighborhoods, providing evidence of dense representational convergence consistent with the hypothesis posed in our first research question in Sec.~\ref{sec:intr_section}. In particular, DINOv3 achieves a CKA score of $0.567$ when paired with Qwen3-Embedding-8B, compared with slightly above $0.20$ for the pairing of DINO and BERT Mini. This corresponds to a nearly threefold increase in alignment across newer generations of vision models and newer, larger text models. Moreover, DINOv3 and Qwen3-Embedding-8B achieve a $k$-NN overlap of $0.341$. With $k=10$, this means that, on average across all evaluated concepts, approximately $3.4$ of the $10$ nearest neighbors of a concept are shared between the two latent spaces. This degree of neighborhood agreement is particularly notable given that the models are trained independently and operate on different modalities.
\\ The corresponding concept spaces for DINOv3 and Qwen3-Embedding-8B are illustrated in Figure~\ref{fig:linear_mapping}. Semantically similar concepts cluster together in both spaces, illustrating the similarity of their neighborhood structure despite the absence of joint training. This shared structure provides a basis for learning a cross-modal mapping.
\\Overall, these findings support the existence of convergence between category-level summaries of dense visual features (category prototypes) and textual representations, extending the scope of the Platonic Representation Hypothesis \citep{huh2024platonic} beyond global image representations to dense visual representations summarized at the category level, rather than whole-image and caption representations. Additional vision encoders and evaluation configurations are reported in Appendix~\ref{sec:convergence_appendix}.

\subsection{Linear Cross-Modal Mapping}
\label{sec:mapping_results}

We divide the $3{,}440$ concepts into fixed, disjoint training
and test sets using an $80/20$ split shared across all model
pairs, ending up constructing $\mathcal{C}_{map}$ and $\mathcal{C}_{test}$ splits. Following Sec.~\ref{sec:mapping}, we independently
fit text-to-vision and vision-to-text linear maps.
We center prototypes using training-set means and use a
small ridge penalty ($\lambda=10^{-2}$) when estimating $\mathbf{W}$ for numerical stability.

\begin{figure*}[t]
    \centering
    \includegraphics[width=0.95\linewidth]{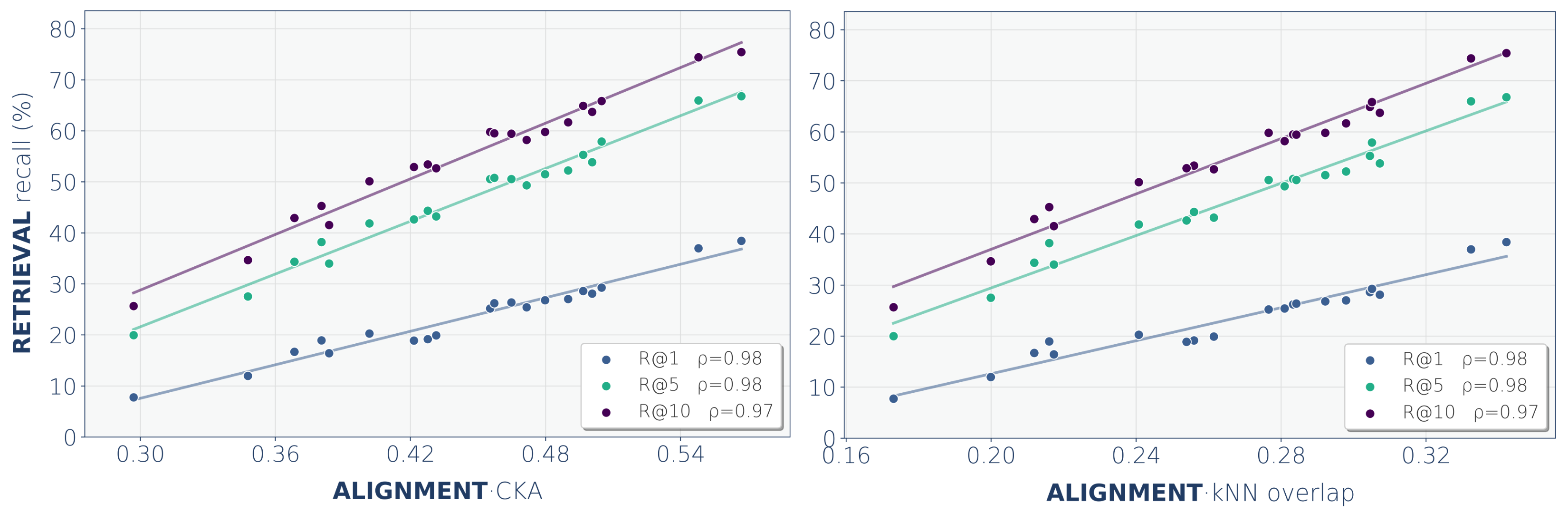}
    \caption{Held-out retrieval (R@1, R@5, and R@10, averaged across both directions) versus CKA (left) and $k$-NN overlap (right). Each point represents a DINOv3-text encoder pair; higher alignment is associated with better retrieval.}
    \label{fig:cka_vs_ret}
\end{figure*}

\textbf{Retrieval of unseen concepts.} Following Sec.~\ref{sec:downstream}, we project each held-out
prototype into the opposite modality and rank the held-out
target prototypes by cosine similarity. We report Recall@$1$,
@$5$, and @$10$, averaged across both mapping directions.
\begin{wrapfigure}{r}{0.44\textwidth}
    \centering
    \includegraphics[width=\linewidth]{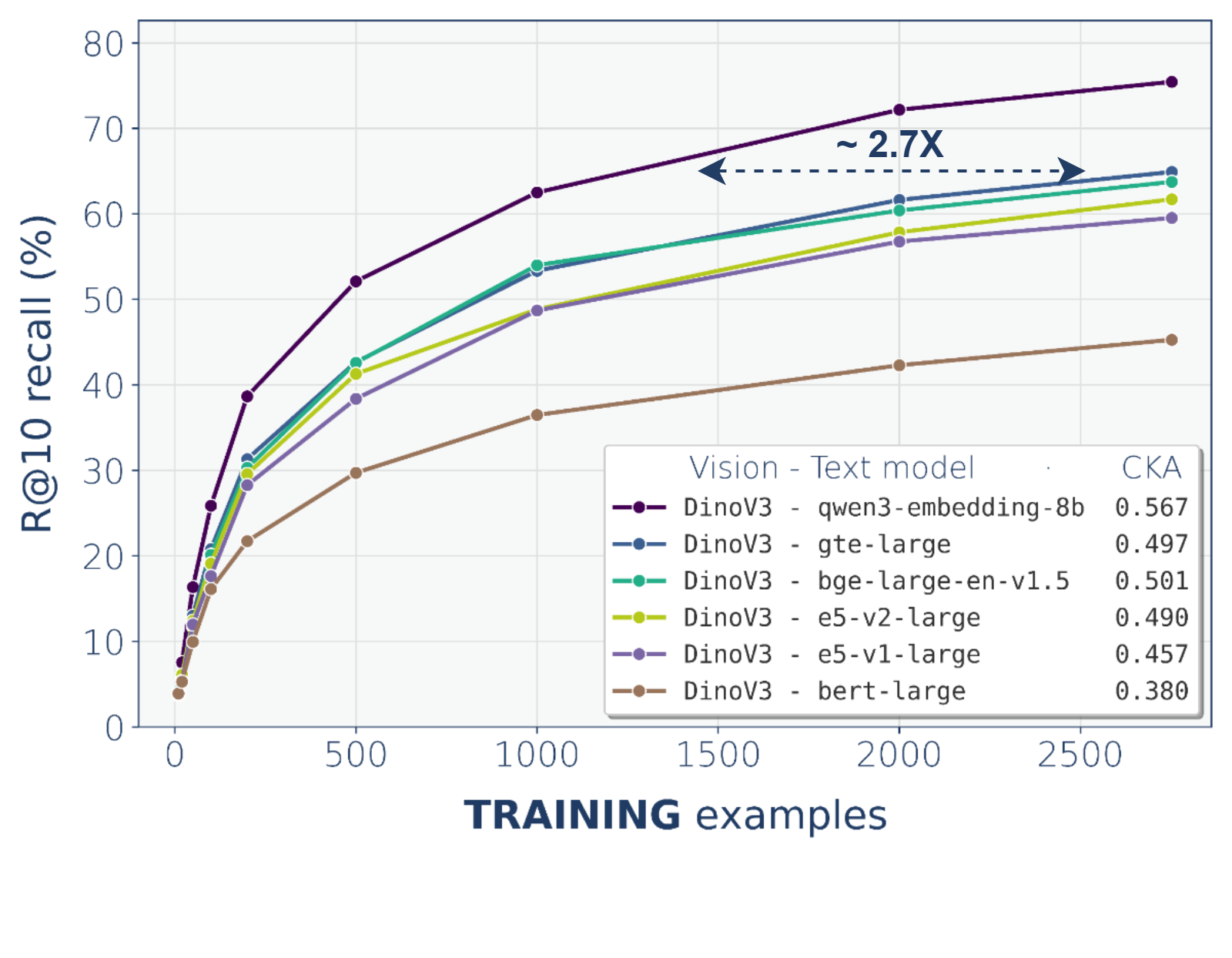}
    \vspace{-30pt}
    \caption{R@10 vs. number of training concepts for DINOv3 and different text encoders. Higher alignment (CKA, in the legend) is associated with better retrieval and greater sample efficiency.}
    \label{fig:cka_vs_n_train}
\end{wrapfigure}
In Fig.~\ref{fig:cka_vs_ret}, each point represents DINOv3
paired with a different text encoder.
These results show that both CKA and $k$-NN overlap are strongly correlated with retrieval performance, providing empirical support for our second hypothesis introduced in Sec.~\ref{sec:intr_section}. Quantitatively, CKA achieves Spearman correlation coefficients of $0.975$, $0.979$, and $0.971$ with R@$1$, R@$5$, and R@$10$, respectively. These strong correlations provide evidence that greater alignment between the visual and textual representation spaces is associated with mappings that generalize more effectively to categories unseen during fitting.

\textbf{Sample efficiency.}
We investigate the sample efficiency of different cross-modal mappings by varying the number of training concepts, using shared subsets and a fixed held-out test set. Figure~\ref{fig:cka_vs_n_train} compares DINOv3 paired with different text encoders. More strongly aligned vision-language representation spaces achieve higher retrieval performance with fewer paired concepts and converge to higher final performance as the amount of supervision increases. These results suggest that stronger intrinsic alignment improves sample efficiency, reducing the amount of paired-concept supervision required to connect independently trained modalities. In particular, as both encoders become more capable and their representation spaces more closely aligned, an effective cross-modal mapping can be learned from substantially fewer paired concepts.

\subsection{Text-Guided Semantic Segmentation}
\label{sec:segmentation_results}

\begin{figure}
    \centering
    \includegraphics[width=0.95\linewidth]{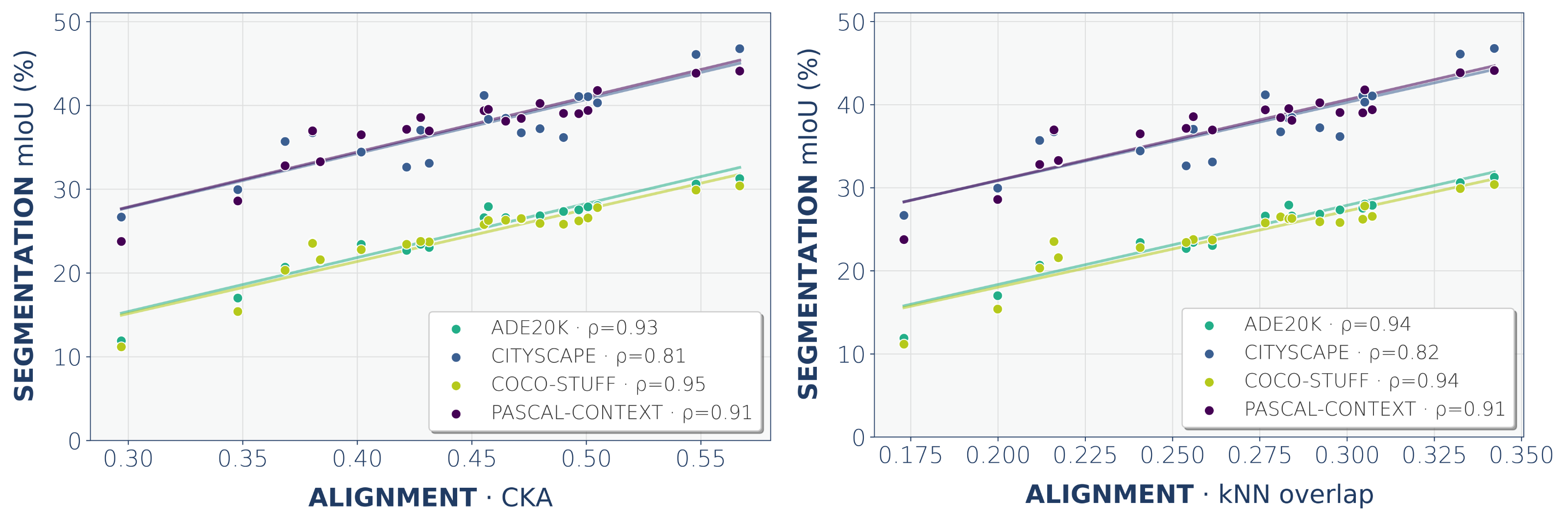}
    \caption{
Intrinsic alignment and semantic segmentation performance.
Each point corresponds to a DINOv3-text encoder pair,
with alignment measured before mapping and mIoU evaluated
using mapped textual prototypes as patch classifiers.
Higher alignment is associated with higher mIoU.The mapping is trained with target-category supervision,
including prototypes of all evaluation classes.}
    \label{fig:cka_vs_miou}
\end{figure}

In this task, we test whether cross-modal compatibility translates into accurate dense semantic prediction on ADE20K, Cityscapes,
COCO-Stuff, and PASCAL-Context, using their respective
$150$, $19$, $171$, and $59$ classes.
We fix DINOv3 as the visual backbone and evaluate mappings
from different text encoders, each fitted on the complete
vocabulary $\mathcal{C}$. This vocabulary includes all evaluation classes, whose visual
prototypes are constructed from training annotations of the corresponding
datasets.
Following Sec.~\ref{sec:downstream}, we project each dataset
textual class prototypes into the visual space and score
normalized image patch tokens by cosine similarity.
We bilinearly upsample the resulting class-score maps to
image resolution and assign each pixel its highest-scoring
class. We report mean Intersection-over-Union (mIoU) on
the evaluation splits, without training a segmentation decoder.
Similarly to the retrieval setting, Figure~\ref{fig:cka_vs_miou} shows that higher intrinsic alignment is associated with higher mIoU across all four datasets. More aligned text and vision representations yield mapped classifiers that better preserve semantic distinctions at individual image locations. These results extend the category-level retrieval findings to a dense prediction task, further supporting the practical relevance of representational convergence. More interestingly, this setting directly tests whether semantic knowledge can be transferred from the textual to the visual modality: the inputs are textual class labels, while the outputs are spatially localized pixel predictions. Additional details and results are listed in Appendix~\ref{sec:segmentation_appendix}.

\begin{wrapfigure}{r}{0.44\textwidth}
    \centering
    \vspace{-50pt}
    \includegraphics[width=\linewidth]{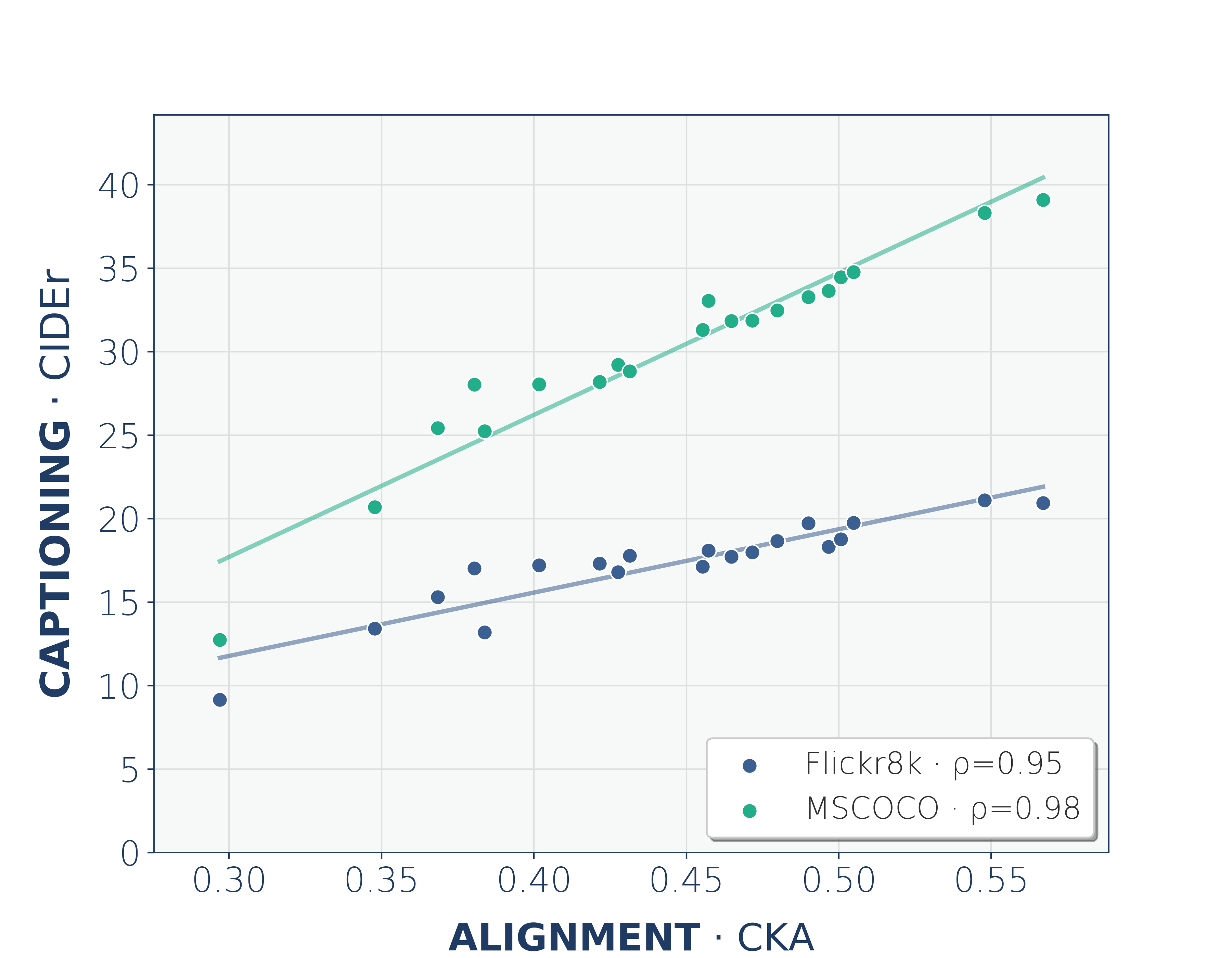}
    \caption{
Intrinsic alignment and zero-shot image captioning performance
on Flickr8k and MS COCO.
Each point represents a DINOv3-text encoder pair.
}
    \label{fig:alignment_captioning}
\end{wrapfigure}
\subsection{Zero-Shot Image Captioning}
\label{sec:captioning_results}

Complementing the semantic segmentation analysis presented above, in this task we investigate the reverse direction of cross-modal transfer: how visual information at the pixel level can be mapped into the textual modality for the downstream objective of text generation. Following Sec.~\ref{sec:downstream},
we cluster DINOv3 spatial tokens using $k$-means and assign each centroid its nearest mapped textual
prototype from the full $3{,}440$-concept vocabulary.
Repeated labels are merged into a textual summary retaining
cluster multiplicities, patch counts, and matching scores.
A frozen LLM generates a caption from this summary alone,
without access to the image or visual features. We use QWEN3-8B as frozen caption generator LLM.
We evaluate on Flickr8k and the MS COCO  evaluation
split using BLEU-4, METEOR, CIDEr, and SPICE, without
caption-specific training.
All the details appear in Appendix~\ref{sec:captioning_appendix}.
As for the previous tasks, also Figure~\ref{fig:alignment_captioning} shows a strong positive
association between intrinsic alignment and caption quality
across the evaluated DINOv3-text encoder pairs.
More aligned pairs provide semantic summaries that support
more accurate captions, extending the alignment-performance
relationship to text generation too.
Together with the retrieval and segmentation experiments, these results provide strong empirical support for our final research question in Sec.~\ref{sec:intr_section}, showing that the degree of intrinsic alignment between independently trained vision and text representation spaces is strongly associated with performance on downstream tasks that require cross-modal interaction.

\section{Conclusion}

We show that vision-language representational convergence extends
to semantic prototypes derived from dense visual features.
Across model generations and scales, stronger alignment is
associated with more accurate linear mappings, better generalization
to unseen categories, and greater sample efficiency.
More aligned pairs also achieve better text-guided segmentation
and zero-shot captioning performance.
These results connect representational compatibility with
cross-modal learnability and semantic transfer, supporting
alignment as a criterion for connecting independently trained
vision and language models.

\subsection*{AI use statement}

In this work, we used generative AI tools for writing assistance, i.e., polishing and proofreading the text (grammar and formatting). We have not used generative AI tools for research ideation or methodology design. These were carried out entirely by the authors. Retrieval of related work and literature review were conducted manually by the authors. All technical claims, experimental results, and artifacts were produced by the authors. We take full responsibility for the final content of this work, including all text, claims, and artifacts.

\subsection*{Reproducibility statement}

To support reproducibility, we describe the construction and normalization of visual and textual semantic prototypes in Section~\ref{sec:dense_convergence}, with datasets, extraction settings, and prompt aggregation described in Section~\ref{sec:prototype_construction} and Table~\ref{tab:semantic_datasets}. The representational alignment metrics are introduced in Section~\ref{sec:metrics} and formally defined in Appendix~\ref{sec:metrics_appendix}, including linear CKA in Eq.~\ref{eq:linear_cka_metrics}. Section~\ref{sec:mapping} describes linear cross-modal mapping, while Appendix~\ref{app:alignment_mapping} provides the assumptions and complete proof of the relationship between alignment and optimal linear reconstruction in Eq.~\ref{eq:alignment_reconstruction}. The concept split, centering, regularization, and held-out retrieval protocol are reported in Section~\ref{sec:mapping_results}. Downstream prediction procedures are described in Section~\ref{sec:downstream}, with segmentation and captioning evaluations presented in Sections~\ref{sec:segmentation_results} and~\ref{sec:captioning_results}, respectively. Our anonymized code repository is available at \url{https://anonymous.4open.science/r/TEXT-VISION-ALIGNMENT-D059/}.

\bibliography{iclr2027_conference}
\bibliographystyle{iclr2027_conference}

\appendix
\section{Appendix}

\subsection{Measuring Representational Convergence}
\label{sec:metrics_appendix}

Let $c_1,\ldots,c_n\in\mathcal{C}$ be the $n\geq 2$ distinct concepts used
in an alignment comparison. Following Sec.~\ref{sec:dense_convergence},
their normalized visual and textual prototypes are
$\tilde{\mathbf{v}}_{c_i}\in\mathbb{R}^{d_V}$ and
$\tilde{\mathbf{t}}_{c_i}\in\mathbb{R}^{d_T}$. We collect them in matrices
$\mathbf{V}\in\mathbb{R}^{n\times d_V}$ and
$\mathbf{T}\in\mathbb{R}^{n\times d_T}$ with corresponding rows:
\[
\mathbf{V}_{i,:}=\tilde{\mathbf{v}}_{c_i}^{\top},
\qquad
\mathbf{T}_{i,:}=\tilde{\mathbf{t}}_{c_i}^{\top},
\qquad i=1,\ldots,n.
\]
Using the linear kernel $\kappa(\mathbf{a},\mathbf{b})=\mathbf{a}^{\top}\mathbf{b}$
in each modality, we obtain the Gram matrices
\[
\mathbf{K}_V=\mathbf{V}\mathbf{V}^{\top},
\qquad
\mathbf{K}_T=\mathbf{T}\mathbf{T}^{\top}.
\]
Their entries are cosine similarities because the prototype rows have unit
norm. All three metrics use the same ordered concept set, without learning
a cross-modal mapping.

\paragraph{Centered Kernel Alignment with a linear kernel (CKA).}
\label{app:linear_cka}
Define the centering matrix and the double-centered Gram matrices as
\[
\mathbf{H}=\mathbf{I}_n-\frac{1}{n}\mathbf{1}\mathbf{1}^{\top},
\qquad
\bar{\mathbf{K}}_V=\mathbf{H}\mathbf{K}_V\mathbf{H},
\qquad
\bar{\mathbf{K}}_T=\mathbf{H}\mathbf{K}_T\mathbf{H},
\]
where $\mathbf{1}\in\mathbb{R}^{n}$ is the all-ones vector. The empirical
\emph{Hilbert-Schmidt Independence Criterion} (HSIC) is
\[
\operatorname{HSIC}(\mathbf{K}_V,\mathbf{K}_T)
=\frac{1}{(n-1)^2}
\operatorname{tr}(\bar{\mathbf{K}}_V\bar{\mathbf{K}}_T).
\]
Centered Kernel Alignment is its normalized counterpart
\citep{kornblith2019similarity}:
\begin{equation}
\operatorname{CKA}_{\mathrm{lin}}(\mathbf{V},\mathbf{T})
=\frac{\operatorname{HSIC}(\mathbf{K}_V,\mathbf{K}_T)}
{\sqrt{\operatorname{HSIC}(\mathbf{K}_V,\mathbf{K}_V)
\operatorname{HSIC}(\mathbf{K}_T,\mathbf{K}_T)}}.
\label{eq:linear_cka_metrics}
\end{equation}
For a nonzero denominator, CKA lies in $[0,1]$, with larger values indicating
stronger agreement between the global similarity structures. It is invariant
to isotropic scaling of either representation. Here, CKA always uses the
linear kernels defined above.

\paragraph{$k$-nearest-neighbor overlap.}
For an integer $1\leq k\leq n-1$, define
\[
\mathcal{N}_k^V(i)
=\operatorname{TopK}_{j\in\{1,\ldots,n\}\setminus\{i\}}
(\mathbf{K}_V)_{ij},
\qquad
\mathcal{N}_k^T(i)
=\operatorname{TopK}_{j\in\{1,\ldots,n\}\setminus\{i\}}
(\mathbf{K}_T)_{ij},
\]
where $\operatorname{TopK}$ returns the set of indices of the $k$ largest
entries. Neighbors are selected independently in each modality using the
uncentered cosine similarities; the query itself is excluded. Ties are
resolved by a fixed ordering of concept indices. The overlap is
\[
\operatorname{NNOverlap}_k(\mathbf{V},\mathbf{T})
=\frac{1}{nk}\sum_{i=1}^{n}
\left|\mathcal{N}_k^V(i)\cap\mathcal{N}_k^T(i)\right|.
\]
This is the average fraction of neighbors shared by corresponding concepts
\citep{huh2024platonic}. It lies in $[0,1]$ and equals one exactly when the
two neighbor sets coincide for every query; neighbor ordering within each
set does not affect the score.

\paragraph{Centered Kernel Nearest-Neighbor Alignment (CKNNA).}
CKNNA combines shared-neighbor selection with centered similarity values
\citep{huh2024platonic}. We specify the double-centered form used here by
first constructing the directed neighborhood masks
\[
\mathbf{M}_{ij}^V=\mathbb{1}[j\in\mathcal{N}_k^V(i)],
\qquad
\mathbf{M}_{ij}^T=\mathbb{1}[j\in\mathcal{N}_k^T(i)],
\]
where $\mathbb{1}[\cdot]$ denotes the indicator function. Their diagonal
entries are zero. Let $\odot$ denote elementwise multiplication and
$\langle\mathbf{A},\mathbf{B}\rangle_F
=\operatorname{tr}(\mathbf{A}^{\top}\mathbf{B})$ the Frobenius inner product.
We define
\[
\operatorname{CKNNA}_k(\mathbf{K}_V,\mathbf{K}_T)
=\frac{\left\langle
\mathbf{M}^V\odot\bar{\mathbf{K}}_V,
\mathbf{M}^T\odot\bar{\mathbf{K}}_T
\right\rangle_F}
{\|\mathbf{M}^V\odot\bar{\mathbf{K}}_V\|_F\,
\|\mathbf{M}^T\odot\bar{\mathbf{K}}_T\|_F}.
\]
The numerator sums products of centered similarities only for pairs that
are neighbors in both spaces; each denominator factor uses all neighbors
selected in its own space. Centering is performed on the full Gram matrices
\emph{before} masking, while neighbor selection uses the original Gram
matrices. The score is defined when both denominator factors are nonzero
and, as a normalized Frobenius inner product, lies in $[-1,1]$. Unlike
$k$-NN overlap, it accounts for similarity magnitudes and their signs
relative to the centered geometry.

\subsection{Alignment and Optimal Linear Reconstruction}
\label{app:alignment_mapping}

This section proves Eq.~\ref{eq:alignment_reconstruction} and states the
conditions under which it holds. 

\subsubsection{Idealized equal-rank setting}

\paragraph{Assumptions and whitening.}
Let $n\geq 2$ and $1\leq r\leq n-1$. Consider paired representations
$\mathbf{Q}_T,\mathbf{Q}_V\in\mathbb{R}^{n\times r}$ satisfying
\[
\mathbf{1}^\top\mathbf{Q}_T
=\mathbf{1}^\top\mathbf{Q}_V=\mathbf{0}^\top,
\qquad
\mathbf{Q}_T^\top\mathbf{Q}_T
=\mathbf{Q}_V^\top\mathbf{Q}_V=\mathbf{I}_r.
\]
The first condition requires zero feature means across the $n$ paired
concepts; the second requires equal rank and orthonormal columns. Such
representations can be obtained from any two centered, rank-$r$ matrices
by whitening their nonzero feature subspaces. Specifically, if
$\mathbf{X}=\mathbf{U}\boldsymbol{\Sigma}\mathbf{R}^\top$ is a compact
singular value decomposition, with all $r$ singular values positive, then
$\mathbf{Q}=\mathbf{X}\mathbf{R}\boldsymbol{\Sigma}^{-1}=\mathbf{U}$
has the required properties. This uses unit column norms; the sample
covariance is therefore $\mathbf{I}_r/(n-1)$.

\paragraph{Statement.}
For an unconstrained linear map $\mathbf{W}\in\mathbb{R}^{r\times r}$, define
\[
\mathcal{E}_{T\rightarrow V}^{\star}
=\frac{\min_{\mathbf{W}}
\|\mathbf{Q}_T\mathbf{W}-\mathbf{Q}_V\|_F^2}
{\|\mathbf{Q}_V\|_F^2}.
\]
Then the unique minimizer is
$\mathbf{W}_{\mathrm{ideal}}^\star=\mathbf{Q}_T^\top\mathbf{Q}_V$, and
\[
\mathcal{E}_{T\rightarrow V}^{\star}
=1-\operatorname{CKA}_{\mathrm{lin}}(\mathbf{Q}_T,\mathbf{Q}_V).
\]
In particular, the error is zero if and only if the two matrices have the
same column space, equivalently if and only if their linear CKA is one.

\paragraph{Proof.}
Because the feature means are zero, the linear CKA expression in
Appendix~\ref{app:linear_cka} applies directly. Orthonormality gives
$\|\mathbf{Q}_T^\top\mathbf{Q}_T\|_F
=\|\mathbf{Q}_V^\top\mathbf{Q}_V\|_F=\sqrt{r}$, so
\begin{equation}
\operatorname{CKA}_{\mathrm{lin}}(\mathbf{Q}_T,\mathbf{Q}_V)
=\frac{\|\mathbf{Q}_T^\top\mathbf{Q}_V\|_F^2}{r}.
\label{eq:cka_linear_ideal}
\end{equation}
The least-squares normal equations are
\[
\mathbf{Q}_T^\top\mathbf{Q}_T\mathbf{W}
=\mathbf{Q}_T^\top\mathbf{Q}_V.
\]
Since $\mathbf{Q}_T^\top\mathbf{Q}_T=\mathbf{I}_r$, they yield the unique
minimizer $\mathbf{W}_{\mathrm{ideal}}^\star
=\mathbf{Q}_T^\top\mathbf{Q}_V$. No orthogonality constraint or
regularization is imposed on $\mathbf{W}$.

Let $\mathbf{P}_T=\mathbf{Q}_T\mathbf{Q}_T^\top$. This is a symmetric,
idempotent matrix and hence the orthogonal projector onto
$\operatorname{col}(\mathbf{Q}_T)$. The fitted representation is
$\mathbf{P}_T\mathbf{Q}_V$, while the residual is
$(\mathbf{I}_n-\mathbf{P}_T)\mathbf{Q}_V$. These components are orthogonal
in the Frobenius inner product because
$\mathbf{P}_T(\mathbf{I}_n-\mathbf{P}_T)=\mathbf{0}$. Consequently,
\[
\begin{aligned}
\|\mathbf{Q}_T\mathbf{W}_{\mathrm{ideal}}^\star-\mathbf{Q}_V\|_F^2
&=\|(\mathbf{I}_n-\mathbf{P}_T)\mathbf{Q}_V\|_F^2 \\
&=\|\mathbf{Q}_V\|_F^2-\|\mathbf{P}_T\mathbf{Q}_V\|_F^2 \\
&=r-\|\mathbf{Q}_T^\top\mathbf{Q}_V\|_F^2.
\end{aligned}
\]
The last step uses $\|\mathbf{Q}_V\|_F^2=r$ and
$\|\mathbf{Q}_T\mathbf{A}\|_F^2=\|\mathbf{A}\|_F^2$ for any compatible
$\mathbf{A}$, a consequence of $\mathbf{Q}_T^\top\mathbf{Q}_T=\mathbf{I}_r$.
Dividing by $r$ and substituting Eq.~\ref{eq:cka_linear_ideal} proves the
identity. Zero residual is equivalent to
$\operatorname{col}(\mathbf{Q}_V)\subseteq\operatorname{col}(\mathbf{Q}_T)$;
because both spaces have dimension $r$, this is equality. Reversing the
mapping direction gives the same normalized error in this equal-rank setting.
\hfill$\square$

\subsection{Semantic Prototype Construction Details}
\label{sec:prototype_appendix}

\begin{figure}[t]
    \centering
    \includegraphics[width=\linewidth]{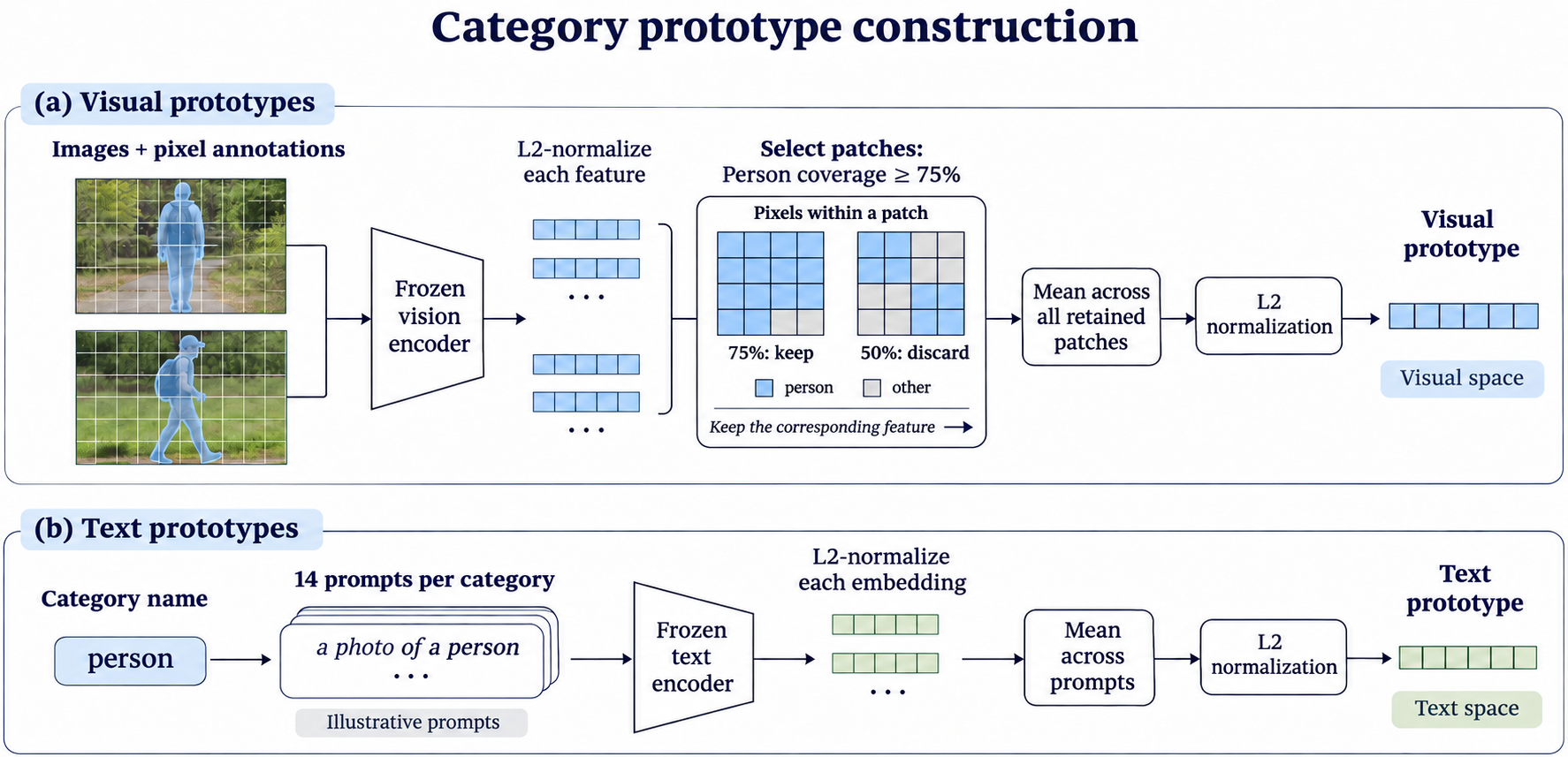}
    \caption{Construction of visual and textual category prototypes by averaging and normalizing selected patch features and prompt embeddings, respectively.}
    \label{fig:prototype_construction}
\end{figure}

\subsection{Text Encoders and Prompt Templates}
\label{sec:text_prototype_appendix}

\paragraph{Datasets.}
Table~\ref{tab:semantic_datasets} reports the datasets and splits used for
prototype extraction. Visual feature extraction and patch selection follow
Section~\ref{sec:prototype_construction}. When an image appears in multiple
datasets, we retain the contributions from each annotation set independently,
since the annotations can describe different semantic content. In particular,
COCO-Object and COCO-Stuff share images but contribute their respective
annotations to prototype construction.

\begin{figure}[t]
    \centering
    \includegraphics[width=\linewidth]{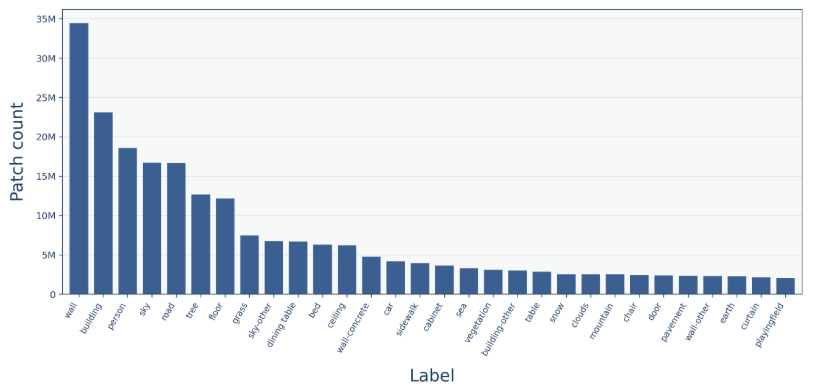}
    \caption{Distribution of extracted patches across the 30 most frequent semantic categories after label cleaning and merging.}
    \label{fig:label_histogram}
\end{figure}

\paragraph{Category cleaning and filtering.}
We standardize category names with respect to capitalization, whitespace,
punctuation, and singular/plural forms. We exclude labels containing the word
\textit{``occluded''}, such as \textit{``person occluded''} and
\textit{``table occluded''}, and remove the trailing word \textit{``crop''},
so that, for example, \textit{``fire crop''} becomes \textit{``fire''}.
Labels with identical names after cleaning are merged into a shared semantic
category. We discard categories with fewer than $10$ extracted patches in
total across all datasets. Together, category cleaning, merging, and filtering
reduce $6{,}440$ raw labels to a vocabulary of $3{,}440$ concepts.
Figure~\ref{fig:label_histogram} shows the histogram of patch counts for
the $30$ categories with the most extracted patches across all datasets.

\subsection{Text Encoders and Prompt Templates}
\label{sec:text_prototype_appendix}

\paragraph{Checkpoints and embedding extraction.}
We evaluate $18$ pretrained text encoders from the Qwen3-Embedding,
E5, GTE, BGE, and BERT families, all obtained from Hugging Face.
Table~\ref{tab:text_checkpoints} lists the exact checkpoint identifiers
and their names in our experiments. We use the embedding interface
provided for each model and retain the checkpoint defaults for maximum
input length and truncation. All encoders remain frozen during prototype
construction and downstream experiments.

\begin{table}[t]
    \centering
    \caption{Text encoders and their Hugging Face checkpoint identifiers. Experiment names are aliases for the listed checkpoints; in particular, }
    \label{tab:text_checkpoints}
    \small
    \setlength{\tabcolsep}{5pt}
    \begin{tabular}{ll}
    \toprule
    Experiment name & Hugging Face checkpoint \\
    \midrule
    \texttt{qwen3-embedding-0.6b} & \path{Qwen/Qwen3-Embedding-0.6B} \\
    \texttt{qwen3-embedding-4b} & \path{Qwen/Qwen3-Embedding-4B} \\
    \texttt{qwen3-embedding-8b} & \path{Qwen/Qwen3-Embedding-8B} \\
    \texttt{e5-v1-small} & \path{intfloat/e5-small} \\
    \texttt{e5-v1-base} & \path{intfloat/e5-base} \\
    \texttt{e5-v1-large} & \path{intfloat/e5-large} \\
    \texttt{e5-v2-small} & \path{intfloat/e5-small-v2} \\
    \texttt{e5-v2-base} & \path{intfloat/e5-base-v2} \\
    \texttt{e5-v2-large} & \path{intfloat/e5-large-v2} \\
    \texttt{gte-small} & \path{thenlper/gte-small} \\
    \texttt{gte-base} & \path{thenlper/gte-base} \\
    \texttt{gte-large} & \path{thenlper/gte-large} \\
    \texttt{bge-small-en-v1.5} & \path{BAAI/bge-small-en-v1.5} \\
    \texttt{bge-base-en-v1.5} & \path{BAAI/bge-base-en-v1.5} \\
    \texttt{bge-large-en-v1.5} & \path{BAAI/bge-large-en-v1.5} \\
    \texttt{bert-mini} & \path{google/bert_uncased_L-4_H-256_A-4} \\
    \texttt{bert-small} & \path{google/bert_uncased_L-4_H-512_A-8} \\
    \texttt{bert-medium} & \path{google/bert_uncased_L-8_H-512_A-8} \\
    \bottomrule
    \end{tabular}
\end{table}

\paragraph{Prompt templates.}
All text models use the same $14$ templates and category vocabulary.
Each prompt embedding is individually $\ell_2$-normalized; the
$14$ embeddings are then averaged and normalized again.
We substitute each cleaned category name for \texttt{\{label\}} in
the following templates, preserving the capitalization and punctuation shown:
\begin{quote}
\small
\begin{verbatim}
{label}
a {label}
A photo of a {label}
a photo of {label}
the object is a {label}
a close-up photo of {label}
a cropped photo of {label}
a photo of the large {label}
a photo of the small {label}
a low-resolution photo of {label}
a rendering of {label}
a drawing of {label}
art of {label}
{label} in a video game
\end{verbatim}
\end{quote}

\subsection{Additional Dense Representational Convergence Analyses}
\label{sec:convergence_appendix}

\paragraph{Evaluation protocol.}
We use the same $1{,}024$ categories for every encoder pair, selected
from the $3{,}440$-concept vocabulary by the largest retained-patch
counts in the DINOv3 extraction. Counts are aggregated across datasets
for each cleaned category as described in Appendix~\ref{sec:prototype_appendix}.
The selected category identities and their ordering are fixed across
comparisons. We measure alignment in the original representation spaces,
without learning a cross-modal mapping, using linear CKA, $k$-NN overlap,
and CKNNA. Both neighborhood metrics use cosine similarity and $k=10$;
formal definitions appear in Appendix~\ref{sec:metrics_appendix}.

\paragraph{Model generations and scale.}
The main comparisons across DINO generations are shown in
Figure~\ref{fig:alignment}. Within DINOv3, we evaluate ViT-S/16,
ViT-B/16, and ViT-L/16. The scaling panel in that figure shows increasing
neighborhood overlap with larger DINOv3 models. Text encoders and their
checkpoint identifiers are listed in Appendix~\ref{sec:text_prototype_appendix}.

\begin{figure}
    \centering
    \includegraphics[width=\linewidth]{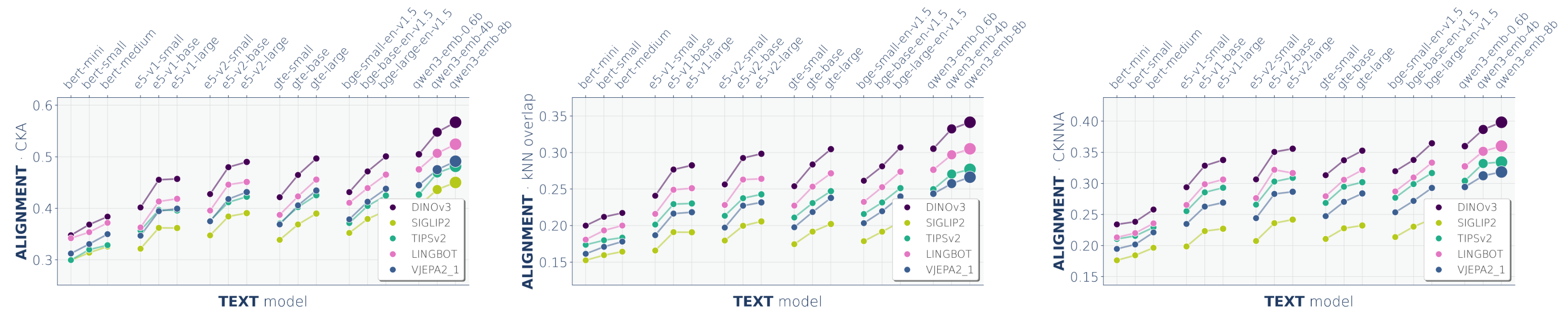}
    \caption{Dense representational alignment across vision encoder families with ViT-L backbones. Linear CKA (left), $k$-NN overlap (center), and CKNNA (right) are computed on the same $1{,}024$ categories, with $k=10$ for neighborhood metrics. Colors identify vision encoders; text encoders are grouped by family and ordered by size. Alignment generally increases with text-model size within each family, with DINOv3 attaining the highest scores across the displayed comparisons.
}
    \label{fig:all_vision_models}
\end{figure}

\paragraph{Additional vision encoders.}
We extend the comparison to SigLIP2, TIPSv2, LingBot, and V-JEPA~2.1,
using ViT-L configurations for the cross-family comparison.
The Hugging Face checkpoints are
\path{google/siglip2-large-patch16-256},
\path{google/tipsv2-l14}, and
\path{robbyant/lingbot-vision-vit-large}, respectively.
For V-JEPA~2.1, we use \path{vjepa2_1_vit_large_384} from the
\href{https://github.com/facebookresearch/vjepa2}{official V-JEPA repository}.
Figure~\ref{fig:all_vision_models} compares their alignment with the
text encoders under the shared evaluation protocol.

\begin{figure}
    \centering
    \includegraphics[width=\linewidth]{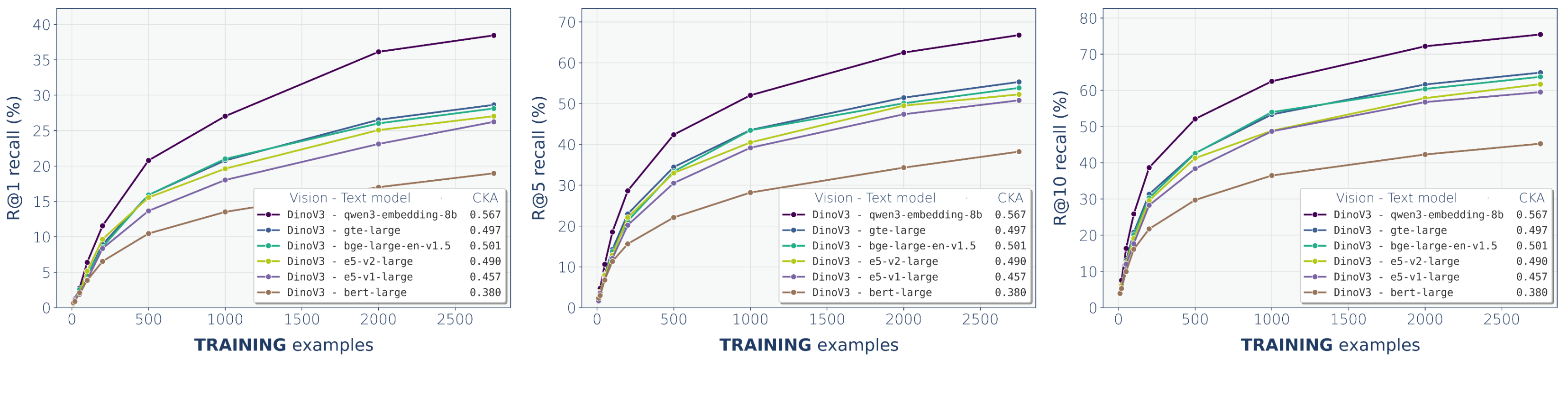}
    \caption{Cross-modal retrieval performance versus the number of training concepts. Recall@1 (left), Recall@5 (center), and Recall@10 (right) are averaged across text-to-vision and vision-to-text retrieval on a fixed held-out concept set. Each curve pairs DINOv3 with a different text encoder; pre-mapping CKA scores are reported in the legends. Better-aligned pairs generally achieve higher recall with fewer training concepts.
}
    \label{fig:ret_vs_samples_all}
\end{figure}
\begin{figure}
    \centering
    \includegraphics[width=\linewidth]{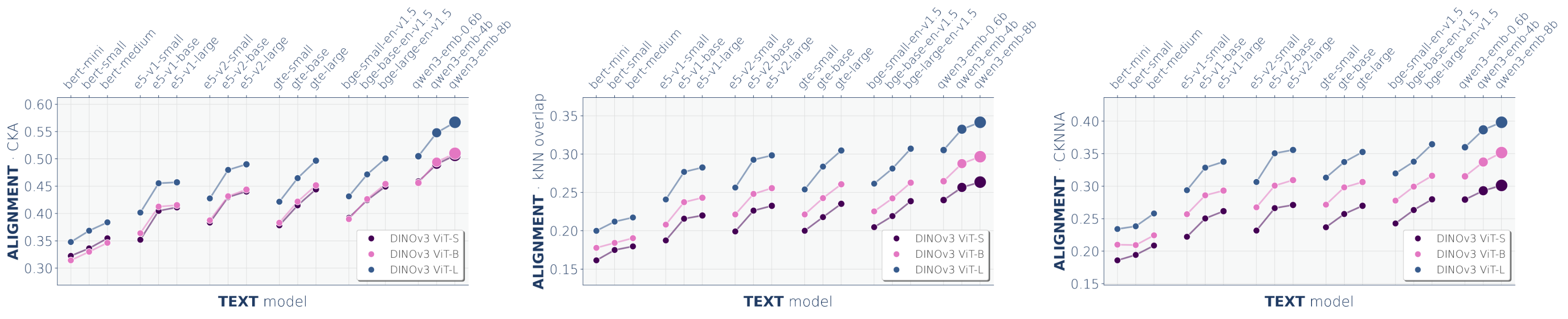}
    \caption{Dense representational alignment across DINOv3 model sizes. ViT-S, ViT-B, and ViT-L are compared with the same text encoders on a shared set of semantic categories. Alignment generally increases with vision-model size and with text-model size within each text encoder family.
}
    \label{fig:dinov3_family}
\end{figure}

\begin{figure}
    \centering
    \includegraphics[width=\linewidth]{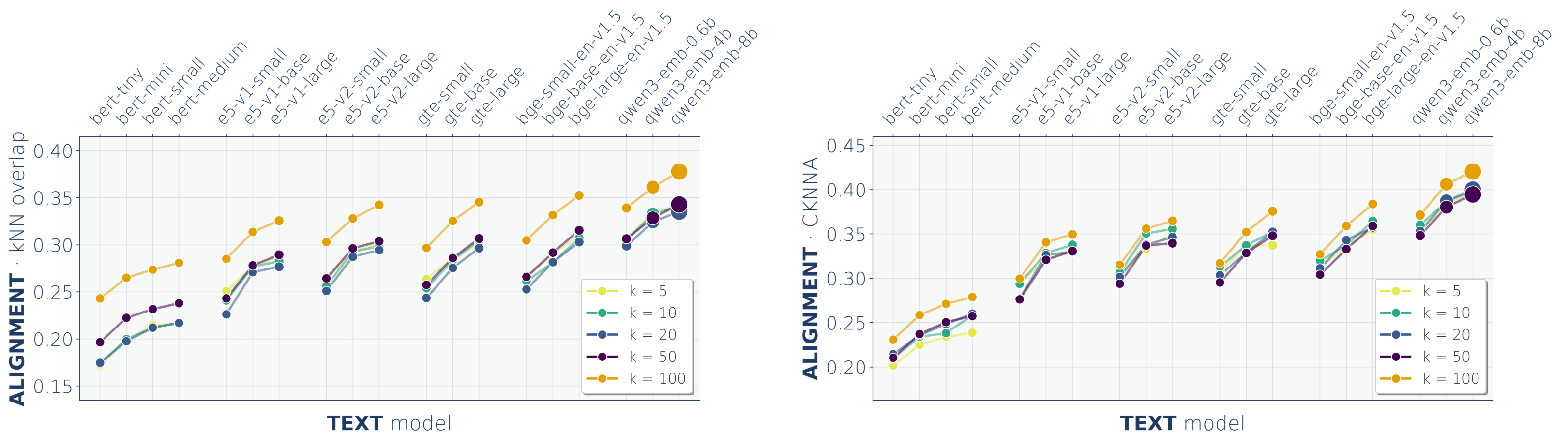}
    \caption{Sensitivity of neighborhood-based alignment to neighborhood size. $k$-NN overlap (left) and CKNNA (right) are reported for DINOv3 paired with different text encoders using $k\in{5,10,20,50,100}$. Text encoders are grouped by family and ordered by size. Larger neighborhoods generally yield higher scores, while the relative ordering of text encoders and within-family scaling trends remain largely consistent.
}
    \label{fig:k-ablation}
\end{figure}

\paragraph{Observed alignment trends.}
Across the vision encoders in Figure~\ref{fig:all_vision_models},
alignment generally increases with text-model size within each text
encoder family, following the trend observed for the DINO models.
DINOv3 achieves the highest alignment scores across the displayed
text-encoder comparisons for all three metrics. SigLIP2, TIPSv2,
LingBot, and V-JEPA~2.1 exhibit similar within-family text-model
scaling trends, although their absolute alignment scores differ.

\paragraph{Sensitivity to evaluation settings.}
We examine how alignment scores vary with neighborhood size and
the number of evaluated concepts.
Figure~\ref{fig:k-ablation} reports $k$-NN overlap and CKNNA for
$k\in\{5,10,20,50,100\}$, using DINOv3 paired with different text
encoders. Larger neighborhoods generally yield higher alignment
scores, while the relative ordering of text encoders and the
within-family scaling trends remain largely consistent.

\begin{figure}[t]
    \centering
    \includegraphics[width=\linewidth]{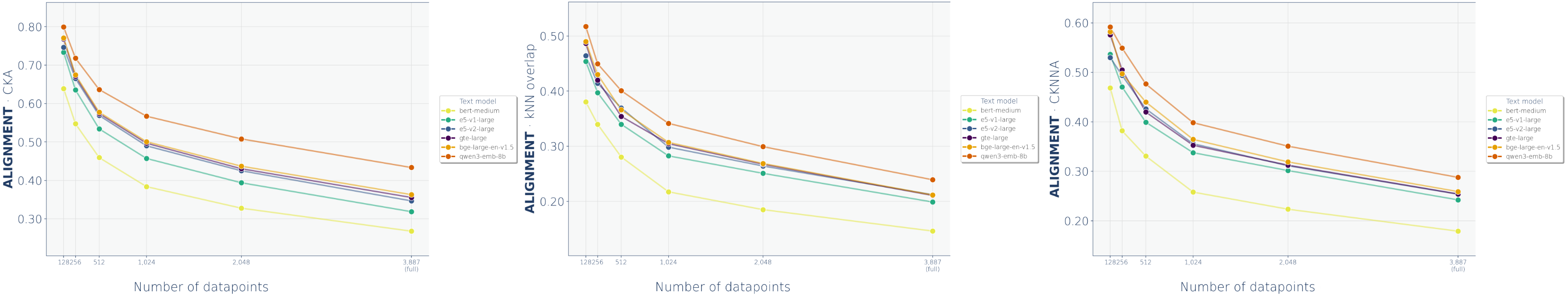}
    \caption{Sensitivity of representational alignment to the number of evaluated concepts. Linear CKA (left), $k$-NN overlap (center), and CKNNA (right) are computed between DINOv3 and different text encoders as the concept set grows. Alignment scores decrease with larger concept sets, while the relative ordering of text encoders remains broadly consistent across evaluation sizes.
}
    \label{fig:alignment_vs_datapoints}
\end{figure}

Figure~\ref{fig:alignment_vs_datapoints} examines linear CKA,
$k$-NN overlap, and CKNNA as the number of evaluated concepts
increases. All three metrics decrease with larger concept sets,
but the relative ordering of the evaluated text encoders remains
broadly stable, with Qwen3-Embedding-8B consistently achieving
the highest alignment. Together, these analyses show that
absolute alignment scores depend on the evaluation settings,
whereas the observed comparisons between text encoders are
largely preserved across the tested configurations.

\begin{figure}[t]
    \centering
    \includegraphics[width=\linewidth]{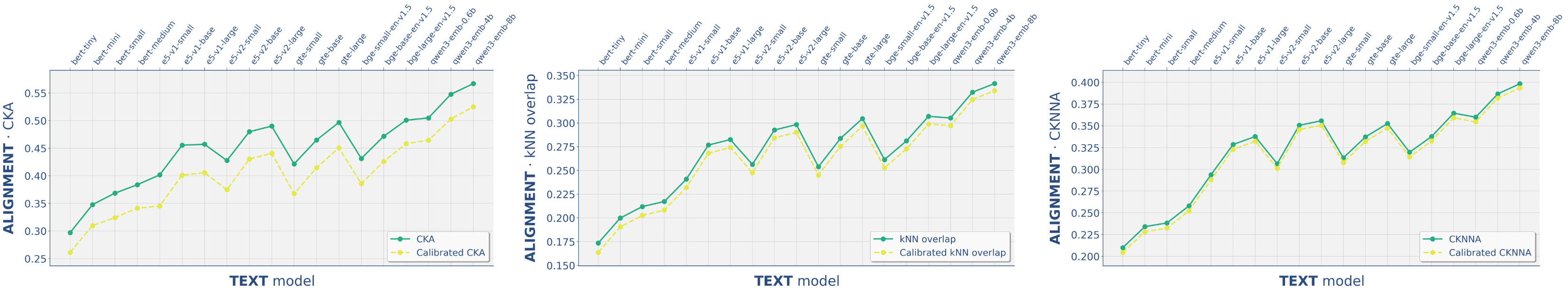}
    \caption{Comparison between the original and null-calibrated alignment metrics for DINOv3 and the selected text encoders. From left to right, we report CKA, \(k\)-NN overlap, and CKNNA; calibrated scores are obtained using the permutation-based procedure of Gröger et al. Across all three metrics, calibration shifts the absolute values while preserving the same qualitative trends across text-model families and scales, indicating that the observed alignment patterns are not driven by metric-specific null baselines.
}
    \label{fig:alignment_calibrated}
\end{figure}
\paragraph{Null-calibrated alignment metrics.}
As an additional robustness analysis, we report null-calibrated versions
of all three alignment metrics following the permutation-based framework
of \citet{groger2026revisiting}. Calibration provides each similarity
measure with an empirical chance-level reference and controls for positive
null baselines that can arise as a function of representation dimensionality
and finite sample size. For each encoder pair and metric
$s(\cdot,\cdot)$, we first compute the observed alignment
\[
s_{\mathrm{obs}} = s(V,T).
\]
We then generate $K=200$ null scores by randomly permuting the
correspondence between visual and textual concepts while leaving the
internal geometry of each representation unchanged:
\[
s^{(r)}
=
s\!\left(V,\pi_r(T)\right),
\qquad
r=1,\ldots,K.
\]
Following \citet{groger2026revisiting}, we combine the observed score
with the $K$ permutation scores and define the right-tail critical value
at $\alpha=0.05$ as
\[
\tau_{\alpha}
=
s_{\left(\left\lceil
(1-\alpha)(K+1)
\right\rceil\right)},
\]
where $s_{(j)}$ denotes the $j$-th order statistic of
$\{s_{\mathrm{obs}},s^{(1)},\ldots,s^{(K)}\}$. Since the alignment
metrics considered here have maximum value $s_{\max}=1$, the calibrated
score is
\[
s_{\mathrm{cal}}
=
\max\left(
\frac{s_{\mathrm{obs}}-\tau_{\alpha}}
     {1-\tau_{\alpha}},
0
\right).
\]
We additionally compute the corresponding permutation $p$-value as
\[
p
=
\frac{
1+\sum_{r=1}^{K}
\mathbb{1}\!\left[s^{(r)}\geq s_{\mathrm{obs}}\right]
}{
K+1
}.
\]
Because our analysis compares one fixed representation from each encoder
rather than selecting the maximum over multiple layer pairs, we use the
scalar calibration procedure rather than aggregation-aware calibration.
Figure~\ref{fig:alignment_calibrated} compares the raw and calibrated
alignment scores. Both lead to the same qualitative outcome: the
cross-modal alignment trends observed with the original metrics are
preserved after null calibration, indicating that the trends reported
in our setting are not explained by the metric-specific permutation
baseline.

\subsection{Comparing Patch-Level and Global Concept Alignment}
\label{sec:patch_cls_alignment}

Our main analysis constructs visual concept prototypes from spatially
localized patch features selected using pixel-level annotations. An
alternative is to represent each concept by averaging global image
embeddings. To isolate the contribution of spatially localized features,
we compare patch-level and global CLS prototypes extracted from the
same images, using the same vision backbone, concept vocabulary, and
text embeddings.

\subsubsection{Experimental Setup}

We use DINOv3 ViT-L/16 as the visual encoder and
Qwen3-Embedding-0.6B, Qwen3-Embedding-4B, and Qwen3-Embedding-8B
as text encoders. We restrict the COCO training set to images containing
exactly one annotated object instance, excluding crowd annotations.
This restriction gives each image an unambiguous target concept for
the global representation, while retaining its original scene and
background. 

The selection yields 13,893 eligible images. We retain object patches
only when strictly more than $75\%$ of their pixels belong to the target
instance. Images without a qualifying patch are removed from both
representation branches, leaving \textbf{13,621 paired images covering
79 concepts}. Consequently, the patch and CLS comparisons use exactly
the same images and concept labels.

For each image, we extract both the native CLS token and the spatial
patch tokens from the same DINOv3 forward pass. The encoder receives
the complete image, resized to dimensions compatible with its patch
grid; no object crop is supplied. Pixel annotations are used only to
select the target object's patch features.

\subsubsection{Prototype Construction and Evaluation}

Let $\mathcal{I}_c$ denote the selected images for concept $c$,
$\mathcal{P}_i$ the qualifying object patches in image $i$,
$\mathbf{z}_{i,p}$ a patch feature, and $\mathbf{g}_i$ the corresponding
global CLS feature. Writing
$\operatorname{norm}(\mathbf{x})=\mathbf{x}/\|\mathbf{x}\|_2$,
we construct the two visual prototypes as
\begin{align}
\mathbf{v}^{\mathrm{patch}}_c
&=
\operatorname{norm}\!\left(
\frac{1}{M_c}
\sum_{i\in\mathcal{I}_c}
\sum_{p\in\mathcal{P}_i}
\operatorname{norm}(\mathbf{z}_{i,p})
\right),
\\
\mathbf{v}^{\mathrm{CLS}}_c
&=
\operatorname{norm}\!\left(
\frac{1}{|\mathcal{I}_c|}
\sum_{i\in\mathcal{I}_c}
\operatorname{norm}(\mathbf{g}_i)
\right),
\end{align}
where $M_c=\sum_{i\in\mathcal{I}_c}|\mathcal{P}_i|$.
The patch prototype therefore follows the patch-count-weighted
aggregation used in our dense representation analysis, whereas the
CLS prototype assigns equal weight to each image.

We compare both visual prototype sets with identical concept-level
text embeddings, using the same prompt ensemble and concept ordering.
We report CKA, kNN overlap, and CKNNA, with $k=10$ for
the two neighborhood metrics. These measurements evaluate intrinsic
representational alignment without fitting a cross-modal mapping.

\subsubsection{Results}

Table~\ref{tab:patch_cls_alignment} reports the complete comparison
for the three Qwen3 text encoders. Patch-level prototypes achieve
higher kNN overlap and CKNNA in every case. For example, with
Qwen3-Embedding-8B, kNN overlap is $0.5152$ for patch prototypes
and $0.4038$ for CLS prototypes, while CKNNA is $0.6346$ and
$0.4865$, respectively. The same ordering holds for the 0.6B
and 4B models.

\begin{table*}[t]
    \centering
    \small
    \setlength{\tabcolsep}{6pt}
    \begin{tabular}{llcccccc}
        \toprule
        &
        & \multicolumn{2}{c}{CKA $\uparrow$}
        & \multicolumn{2}{c}{kNN overlap $\uparrow$}
        & \multicolumn{2}{c}{CKNNA $\uparrow$} \\
        \cmidrule(lr){3-4}
        \cmidrule(lr){5-6}
        \cmidrule(lr){7-8}
        Vision encoder &
        Text encoder
        & Patch & CLS
        & Patch & CLS
        & Patch & CLS \\
        \midrule
        DINOv3 ViT-L/16 &
        Qwen3-Embedding-0.6B
        & \textbf{0.7912} & 0.7471
        & \textbf{0.4924} & 0.3899
        & \textbf{0.6172} & 0.4824 \\
        DINOv3 ViT-L/16 &
        Qwen3-Embedding-4B
        & 0.7910 & \textbf{0.8137}
        & \textbf{0.4949} & 0.4025
        & \textbf{0.5895} & 0.4669 \\
        DINOv3 ViT-L/16 &
        Qwen3-Embedding-8B
        & 0.8074 & \textbf{0.8097}
        & \textbf{0.5152} & 0.4038
        & \textbf{0.6346} & 0.4865 \\
        \bottomrule
    \end{tabular}
    \caption{
        Intrinsic alignment between DINOv3 ViT-L/16 visual concept
        prototypes and Qwen3 text embeddings on 13,621 single-instance
        COCO images covering 79 concepts.
        \textbf{Patch} denotes alignment between object-patch
        centroids and text embeddings; \textbf{CLS} denotes alignment
        between global image-CLS centroids and the same text embeddings.
        Both branches use identical images and concepts.
        Neighborhood metrics use $k=10$.
        Bold indicates the higher score within each metric and row.
    }
    \label{tab:patch_cls_alignment}
\end{table*}

Linear CKA exhibits a different pattern: patch prototypes score higher
with Qwen3-Embedding-0.6B, whereas CLS prototypes score higher with
the 4B and 8B encoders. Thus, the results do not indicate a uniform
advantage for patches across all alignment measures. Instead, their
consistent advantage is in the neighborhood-based metrics, indicating
closer agreement with the local organization of concepts in text space.

\subsubsection{Discussion}

The higher kNN overlap and CKNNA of patch prototypes support a
distinction in representational granularity that is important for
local-concept alignment. Object-selected patches provide a spatially
grounded representation of the target concept, whereas a global CLS
vector summarizes the complete image. Even when only one object
instance is annotated, the global representation can encode scene
and background information that may shift the concept's position
and neighborhood in latent space.
These findings are consistent with spatial selection improving
local semantic correspondence, although this experiment does not
directly establish background information as the cause of the
observed differences.

\subsection{Additional Semantic Segmentation Results}
\label{sec:segmentation_appendix}

\begin{figure}[t]
    \centering
    \includegraphics[width=\linewidth]{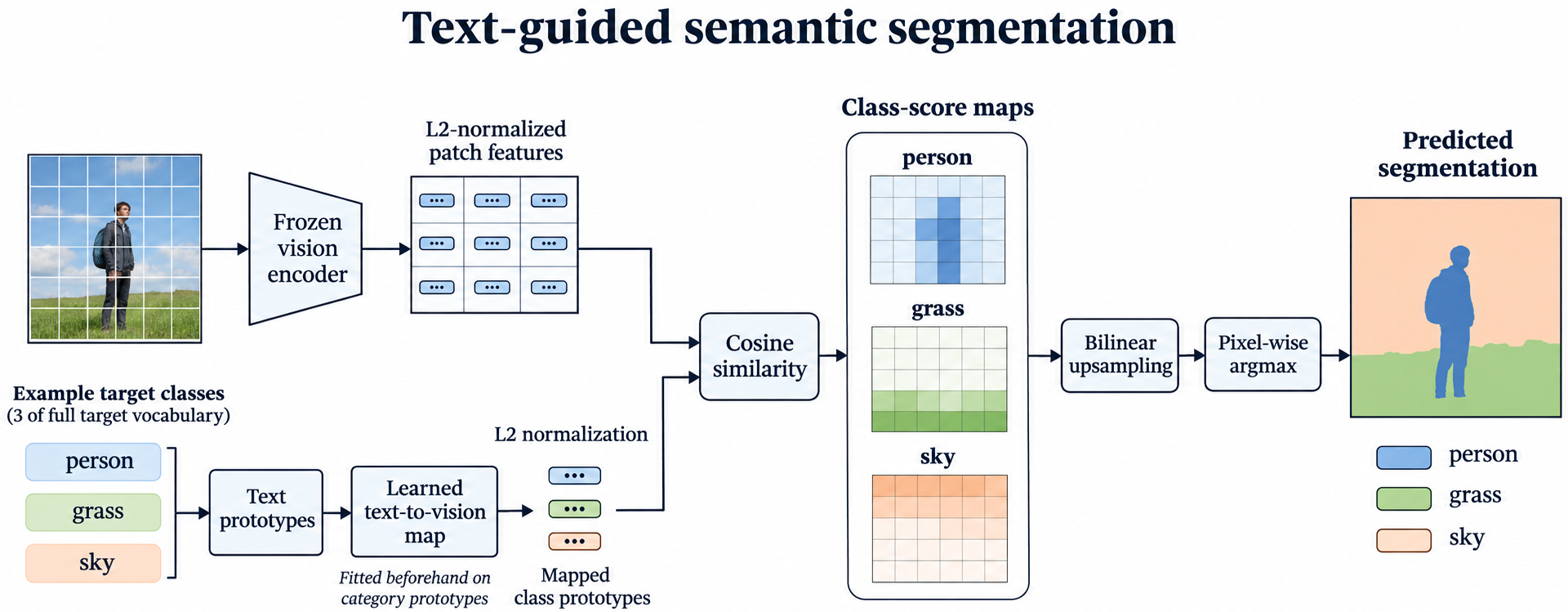}
    \caption{Text-guided segmentation using mapped textual prototypes to score image patches, followed by bilinear upsampling and pixel-wise classification.}
    \label{fig:prototype_construction}
\end{figure}

\subsubsection{Alignment and Segmentation Performance}
\label{sec:segmentation_alignment_appendix}

\begin{figure}[t]
    \centering
    \includegraphics[width=\linewidth]{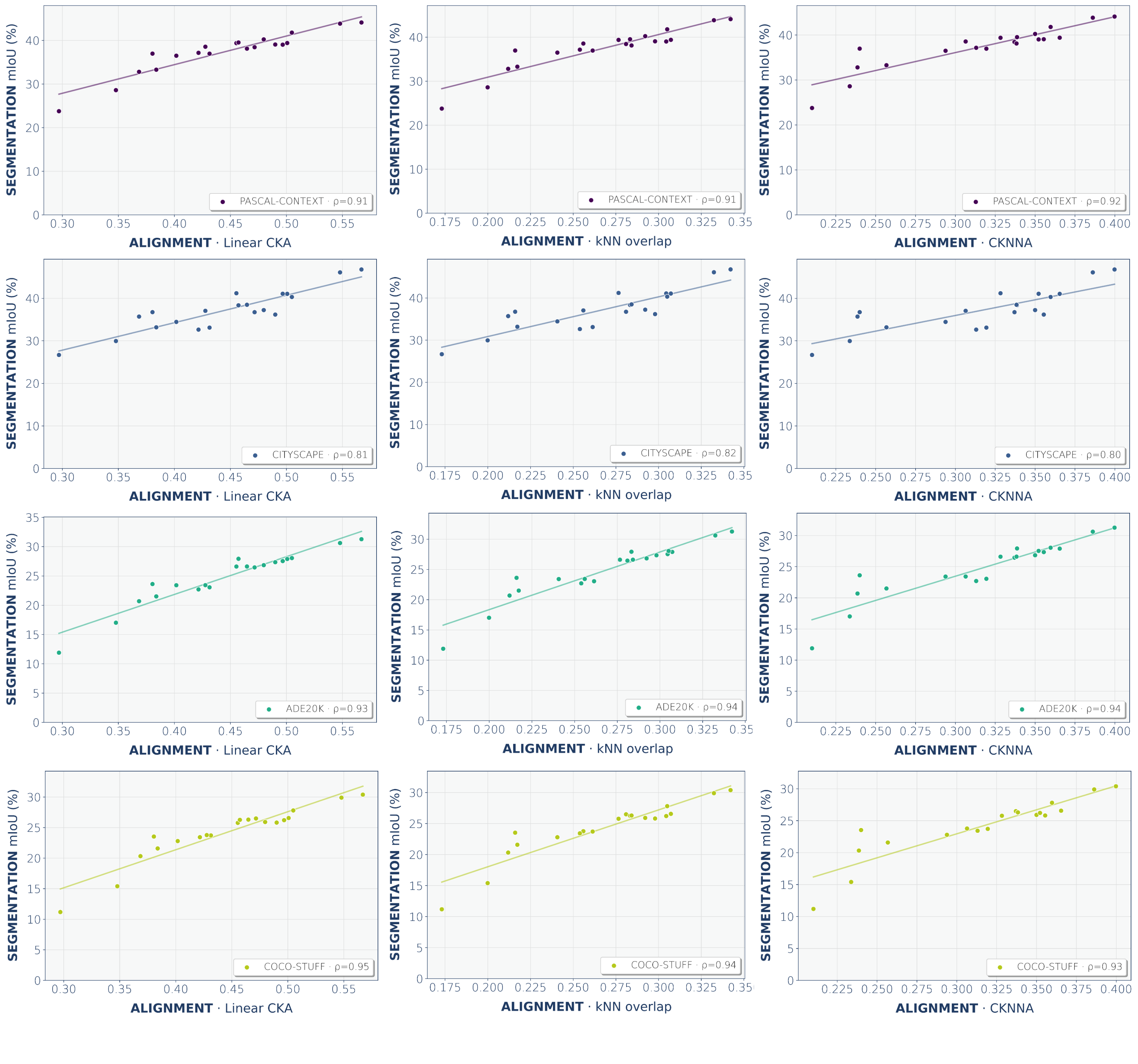}
    \caption{Intrinsic alignment and semantic segmentation performance on PASCAL-Context, COCO-Stuff, Cityscapes, and ADE20K. Each point represents DINOv3 paired with a different text encoder. Pre-mapping linear CKA, $k$-NN overlap, and CKNNA are compared with mIoU obtained in the Full-Mapping setting, using the complete concept vocabulary to fit the text-to-vision map.}
    \label{fig:align_vs_segm_all}
\end{figure}

Figure~\ref{fig:align_vs_segm_all} completes the analysis in
Section~\ref{sec:segmentation_results} and Figure~\ref{fig:cka_vs_miou}
by reporting segmentation performance against all three alignment metrics:
linear CKA, $k$-NN overlap, and CKNNA, on PASCAL-Context, COCO-Stuff,
Cityscapes, and ADE20K. Each point corresponds to DINOv3 paired with a
different text encoder. Alignment is measured before mapping, while mIoU
is obtained using the Full-Mapping setting described in the main paper,
with the map fitted on the complete concept vocabulary. These plots
provide the per-dataset comparisons for each alignment metric under
this shared segmentation protocol.

\subsubsection{Open-Vocabulary Semantic Segmentation}
\label{sec:open_vocabulary_segmentation}

We compare our approach with existing semantic segmentation methods on
PASCAL-Context, COCO-Stuff, Cityscapes, and ADE20K, using the respective
$59$, $171$, $19$, and $150$ evaluation categories.
Table~\ref{tab:vit_large_segmentation} reports mIoU for ViT-L configurations
without mask refinement. Baseline scores are taken from the comparison
reported by \citet{barsellotti2025talk2dino}; we do not re-evaluate these
methods. Both variants of our approach pair frozen DINOv3
with frozen Qwen3-Embedding-8B.

\paragraph{Compared methods.}
MaskCLIP~\citep{zhou2022maskclip} adapts CLIP features for dense prediction.
\href{https://arxiv.org/abs/2312.01597}{SCLIP} modifies CLIP's final-layer
self-attention to improve localization;
\href{https://arxiv.org/abs/2407.12442}{ClearCLIP} modifies the final-layer
feature computation, including removal of the residual connection;
and \href{https://arxiv.org/abs/2404.08181}{NACLIP} incorporates spatial
neighborhood information into attention.
The remaining methods connect self-supervised visual features with language:
\texttt{dino.txt}~\citep{jose2025dinotxt} trains a text encoder to align with
frozen DINOv2, FreeDA~\citep{barsellotti2024freeda} constructs visual
prototypes using diffusion-generated images, ProxyCLIP~\citep{lan2024proxyclip}
uses self-supervised visual features to guide CLIP's dense predictions,
and Talk2DINO~\citep{barsellotti2025talk2dino} learns a mapping from CLIP
text embeddings to DINOv2 features.

\paragraph{Open-vocabulary mapping.}
For each evaluation dataset $D$, we learn a separate text-to-vision map
using all available concepts except those whose category names exactly
match its evaluation categories. Writing $\mathcal{C}_D$ for these
categories, the mapping vocabulary is
\begin{equation}
\mathcal{C}_{\mathrm{map}}^{(D)}=\mathcal{C}\setminus\mathcal{C}_D.
\label{eq:segmentation_heldout_vocabulary}
\end{equation}
For ADE20K, this leaves $3{,}440-150=3{,}290$ training concepts.
We fit a single linear map for each dataset using ridge regression,
following the centering and regularization settings in
Section~\ref{sec:mapping_results}. At inference, we project the textual
prototypes of the excluded evaluation categories into the visual space
and apply the patch scoring and bilinear upsampling procedure in
Section~\ref{sec:downstream}. This setting tests transfer to category
prototypes excluded from mapping training. Exclusion is based on exact
category-name matches; semantically related categories may remain in the
training vocabulary.

\paragraph{Full-Mapping with target-category supervision.}
This is the setting used in Section~\ref{sec:segmentation_results}, here
reported for DINOv3 paired with Qwen3-Embedding-8B. We fit the map using
the complete $3{,}440$-concept vocabulary, including the evaluation
categories. Supervision enters through the annotation-derived visual
prototypes used to learn the mapping. Both encoders remain frozen, and
inference uses the same procedure as in the open-vocabulary setting,
without a learned segmentation decoder or mask refinement. We report
this setting separately because its mapping has access to target-category
prototypes during training.

\paragraph{Results.}
Our open-vocabulary variant achieves $28.8$ average mIoU, compared with
$26.1$ for \texttt{dino.txt}, $27.8$ for the DINOv2-only FreeDA variant,
and $30.7$ for Talk2DINO. Its $24.5$ mIoU on ADE20K is the highest
among the open-vocabulary entries in Table~\ref{tab:vit_large_segmentation},
while several methods achieve higher scores on the other datasets or
in the overall average. These results show competitive transfer to
held-out categories using a single ridge-regression map and direct
patch classification, without a segmentation-specific architecture.
Full-Mapping achieves $44.1$, $30.4$, $46.8$, and $31.3$ mIoU on
PASCAL-Context, COCO-Stuff, Cityscapes, and ADE20K, respectively,
for an average of $38.1$. Its improvement over the open-vocabulary
variant reflects the setting in which target-category prototypes are
also available for fitting the map.

\begin{table}[t]
    \centering
    \caption{Semantic segmentation performance (mIoU) with ViT-L backbones and no mask refinement. Baseline scores are reproduced from \citet{barsellotti2025talk2dino}. Context, Stuff, City, and ADE denote PASCAL-Context, COCO-Stuff, Cityscapes, and ADE20K; Avg is their unweighted mean. Our Open-Vocabulary variant excludes exact matches to each dataset's evaluation categories from mapping training. Full-Mapping includes these categories and is reported separately as a setting with target-category supervision. Both variants use DINOv3 and Qwen3-Embedding-8B. Bold values identify the Full-Mapping results.}
    \label{tab:vit_large_segmentation}
    \setlength{\tabcolsep}{4pt}
    \renewcommand{\arraystretch}{1.1}
    \resizebox{0.9\linewidth}{!}{%
    \begin{tabular}{ll*{5}{r}}
        \toprule
        & &  \multicolumn{5}{c}{ViT-Large (mIoU)} \\
        \cmidrule(lr){3-7}
        Model & Vision Encoder 
        & Context & Stuff & City & ADE & Avg \\
        \midrule
        \multicolumn{7}{l}{\textit{Without mask refinement}} \\

        MaskCLIP & CLIP 
        & 12.4 & 8.8 & 11.5 & 7.2 & 10.0 \\

        SCLIP & CLIP 
        & 25.2 & 17.6 & 21.3 & 10.9 & 18.7 \\

        ClearCLIP & CLIP 
        & 29.6 & 19.9 & 27.9 & 15.0 & 23.1 \\

        NACLIP & CLIP 
        & 32.1 & 21.4 & 31.4 & 17.3 & 25.5 \\

        \texttt{dino.txt} & DINOv2(reg) 
        & 30.9 & 20.9 & 32.1 & 20.6 & 26.1 \\

        FreeDA & DINOv2 
        & 35.4 & 24.2 & 32.3 & 19.4 & 27.8 \\

        FreeDA & CLIP+DINOv2 
        & 39.7 & 26.3 & 33.6 & 21.4 & 30.2 \\

        ProxyCLIP & CLIP+DINOv2(reg) 
        & 36.2 & 24.6 & 35.2 & 21.6 & 29.4 \\

        ProxyCLIP & CLIP+DINO 
        & 37.7 & 25.6 & 40.1 & 22.6 & 31.5 \\

        Talk2DINO & DINOv2(reg) 
        & 39.1 & 27.0 & 35.8 & 21.1 & 30.7 \\

        \textbf{Our Open-Vocabulary}
        & DINOv3 - QWEN3-Embeddings-8B 
        & 35.3 & 19.7 & 35.7 & 24.5 & 28.8 \\

        \midrule
        \textbf{Our Full-Mapping}
        & DINOv3 - QWEN3-Embeddings-8B 
        & \textbf{44.1} & \textbf{30.4} & \textbf{46.8}
        & \textbf{31.3} & \textbf{38.1} \\

        \bottomrule
    \end{tabular}%
    }
\end{table}


\subsection{Pre-mapping alignment for encoder selection}
\label{app:encoder-selection}

\paragraph{Motivation.}
Open-vocabulary semantic segmentation requires fine-grained visual information
and therefore depends on patch-level representations. In this setting, the
compatibility between frozen vision and text encoders may affect how readily
a learned mapping can connect their feature spaces. We investigate whether
alignment measured \emph{before} fitting this mapping provides a useful signal
for encoder selection. Specifically, we ask whether higher pre-mapping alignment
predicts both a lower final mapping loss and better downstream segmentation
performance.

\paragraph{Experimental setup.}
We use Talk2DINO as the downstream framework and fix the vision encoder to
DINOv3 ViT-L/16 pretrained on LVD-1689M. We consider 18 text encoders:
Qwen3-Embedding (0.6B, 4B, and 8B), E5 v1 and v2 (small, base, and large),
GTE (small, base, and large), BGE en v1.5 (small, base, and large), and
BERT (mini, small, and medium). Both encoders remain frozen, and only the
text-to-vision projection is trained. For every pair, we retain Talk2DINO's
two-layer projection with an intermediate Tanh activation, paired-caption
attention-head selection, and symmetric contrastive objective. The projection
maps each text encoder's output dimension to 1,024 hidden and output
dimensions. Feature extraction uses native text-encoder pooling and DINOv3
attention with rotary positional encoding.

All 18 mappings are trained on the same MSCOCO 2014 training split
(82,783 images and 414,113 captions), using Adam with a learning rate of
$10^{-4}$, batch size 128, fixed temperature $0.07$, and 100 epochs
(seed 123). We preserve the released implementation's additional division
of the contrastive loss by the squared batch size. For readability, the
reported final loss is the epoch-100 symmetric InfoNCE \emph{before} this
additional scaling. We export the final-epoch mapping for every encoder,
without selecting checkpoints using downstream benchmark scores.

We evaluate on the complete validation splits of PASCAL-Context-59,
COCO-Stuff-171, Cityscapes, and ADE20K-150, using Talk2DINO's sliding-window
inference, seven class-name prompts, and PAMR refinement. Prompt embeddings
are averaged before projection, and projected class vectors are normalized.
All mappings use the same evaluation settings. We report mIoU in percent
and its unweighted arithmetic mean across the four datasets. For reference,
we also evaluate the released Talk2DINO mappings pairing CLIP text with
DINOv2 ViT-L and DINOv3 ViT-L. These reference rows use released checkpoints,
rather than additional retraining in our 18-model sweep.

Pre-mapping linear CKA, CKNNA, and kNN overlap are taken from our existing
encoder-alignment experiment, using 1,024 object-category centroids pooled
across the annotated segmentation corpus and a 14-prompt text ensemble.
The neighborhood metrics use $k=10$. These are raw, uncalibrated alignment
scores between the frozen encoders, computed without the learned projection.
Their measurement protocol is distinct from the seven-prompt downstream
segmentation evaluation.

\begin{table*}[t]
\centering
\caption{Complete encoder-selection results. The first two rows use released
Talk2DINO mappings; the remaining rows use our retrained projections.
CKA, CKNNA, and kNN overlap measure pre-mapping encoder alignment.
Loss is the final unscaled symmetric InfoNCE.
PC denotes PASCAL-Context-59 and CS denotes COCO-Stuff-171.
Segmentation scores and their mean are mIoU (\%).
Bold indicates the best score in each segmentation column.
Dashes indicate unavailable alignment and training-loss measurements for
the released reference mappings. Means are computed before rounding.}
\label{tab:encoder-selection-full}
\setlength{\tabcolsep}{3pt}
\footnotesize
\resizebox{\textwidth}{!}{%
\begin{tabular}{llrrrrrrrrr}
\toprule
Vision encoder & Text encoder &
CKA $\uparrow$ & CKNNA $\uparrow$ &
\shortstack{kNN\\overlap $\uparrow$} &
Loss $\downarrow$ &
PC & CS & Cityscapes & ADE20K & Mean $\uparrow$ \\
\midrule
DINOv2 ViT-L & CLIP
& --- & --- & --- & ---
& 42.69 & 29.63 & 38.47 & 22.94 & 33.43 \\
DINOv3 ViT-L & CLIP
& --- & --- & --- & ---
& 44.41 & \textbf{33.76} & 40.48 & 24.77 & 35.85 \\
\midrule
DINOv3 ViT-L & Qwen3-Embedding-0.6B
& 0.505 & 0.360 & 0.305 & 0.6312
& 45.48 & 31.17 & 37.85 & 22.52 & 34.25 \\
DINOv3 ViT-L & Qwen3-Embedding-4B
& 0.548 & 0.387 & 0.332 & 0.4964
& \textbf{46.76} & 33.18 & 39.98 & 25.19 & 36.28 \\
DINOv3 ViT-L & Qwen3-Embedding-8B
& 0.567 & 0.398 & 0.342 & 0.4373
& 45.76 & 33.21 & 40.64 & \textbf{25.96} & \textbf{36.39} \\
\addlinespace[2pt]
DINOv3 ViT-L & E5 v1 small
& 0.402 & 0.294 & 0.241 & 0.8048
& 42.97 & 28.45 & 39.63 & 20.06 & 32.78 \\
DINOv3 ViT-L & E5 v1 base
& 0.455 & 0.329 & 0.277 & 0.6881
& 44.94 & 30.98 & 36.94 & 21.46 & 33.58 \\
DINOv3 ViT-L & E5 v1 large
& 0.457 & 0.338 & 0.283 & 0.6557
& 45.99 & 30.97 & \textbf{41.67} & 22.18 & 35.20 \\
\addlinespace[2pt]
DINOv3 ViT-L & E5 v2 small
& 0.428 & 0.306 & 0.256 & 0.7987
& 42.59 & 27.89 & 36.16 & 18.99 & 31.41 \\
DINOv3 ViT-L & E5 v2 base
& 0.480 & 0.351 & 0.293 & 0.6860
& 44.88 & 30.30 & 38.19 & 21.95 & 33.83 \\
DINOv3 ViT-L & E5 v2 large
& 0.490 & 0.356 & 0.298 & 0.6473
& 45.46 & 29.95 & 40.32 & 21.82 & 34.39 \\
\addlinespace[2pt]
DINOv3 ViT-L & GTE small
& 0.422 & 0.313 & 0.254 & 0.8061
& 44.86 & 29.49 & 36.27 & 20.31 & 32.73 \\
DINOv3 ViT-L & GTE base
& 0.465 & 0.337 & 0.284 & 0.7005
& 46.14 & 31.03 & 37.94 & 21.01 & 34.03 \\
DINOv3 ViT-L & GTE large
& 0.497 & 0.353 & 0.305 & 0.6375
& 45.36 & 32.05 & 40.76 & 23.03 & 35.30 \\
\addlinespace[2pt]
DINOv3 ViT-L & BGE small en v1.5
& 0.431 & 0.320 & 0.261 & 0.8114
& 43.43 & 28.62 & 35.59 & 19.00 & 31.66 \\
DINOv3 ViT-L & BGE base en v1.5
& 0.472 & 0.338 & 0.281 & 0.7018
& 45.03 & 30.77 & 37.09 & 20.64 & 33.38 \\
DINOv3 ViT-L & BGE large en v1.5
& 0.501 & 0.365 & 0.307 & 0.6382
& 45.46 & 30.95 & 37.48 & 22.02 & 33.98 \\
\addlinespace[2pt]
DINOv3 ViT-L & BERT mini
& 0.348 & 0.234 & 0.200 & 1.2170
& 30.97 & 20.71 & 28.67 & 11.29 & 22.91 \\
DINOv3 ViT-L & BERT small
& 0.368 & 0.238 & 0.212 & 0.9808
& 36.40 & 23.06 & 33.61 & 13.11 & 26.55 \\
DINOv3 ViT-L & BERT medium
& 0.384 & 0.258 & 0.217 & 0.9637
& 36.89 & 22.94 & 32.95 & 14.40 & 26.79 \\
\bottomrule
\end{tabular}%
}
\end{table*}

\paragraph{Relationship between alignment and downstream behavior.}
Across the 18 retrained mappings, pre-mapping linear CKA has a Spearman
correlation of $\rho=-0.959$ with final InfoNCE and $\rho=0.895$ with mean
mIoU. Thus, encoder pairs with more aligned original representations tend
to reach both lower mapping losses and better segmentation performance
under the same training procedure. CKNNA and kNN overlap exhibit consistent
relationships (Table~\ref{tab:encoder-selection-correlations}).
These correlations are computed from full-precision measurements and
exclude the released CLIP reference rows.

\begin{table}[t]
\centering
\caption{Spearman rank correlations across the 18 retrained mappings.
Higher alignment is associated with lower final InfoNCE and higher mean mIoU.}
\label{tab:encoder-selection-correlations}
\begin{tabular}{lrr}
\toprule
Alignment metric & Final InfoNCE & Mean mIoU \\
\midrule
Linear CKA  & $-0.959$ & $0.895$ \\
CKNNA       & $-0.953$ & $0.897$ \\
kNN overlap & $-0.965$ & $0.913$ \\
\bottomrule
\end{tabular}
\end{table}

\paragraph{Segmentation results.}
Qwen3-Embedding-8B attains the highest pre-mapping alignment for all three
metrics, the lowest final InfoNCE (0.4373), and the highest mean mIoU (36.39).
It improves mean mIoU by 2.96 percentage points over the original
DINOv2--CLIP configuration (33.43) and by 0.54 points over DINOv3--CLIP
(35.85). Qwen3-Embedding-4B also exceeds the DINOv3--CLIP mean, reaching
36.28. At the other end of the sweep, the BERT variants have the lowest
alignment scores, the highest final losses, and the lowest mean mIoU.

The association does not imply a uniform ranking on every dataset.
Qwen3-Embedding-4B achieves the best PASCAL-Context score (46.76), whereas
E5 v1 large achieves the best Cityscapes score (41.67). The DINOv3--CLIP
reference remains strongest on COCO-Stuff (33.76), while
Qwen3-Embedding-8B performs best on ADE20K (25.96).
Even within a family, higher alignment and a lower loss need not improve
every dataset: Qwen3-Embedding-8B has higher alignment and lower loss than
its 4B counterpart, but a lower PASCAL-Context score. Alignment is therefore
useful for aggregate encoder selection without imposing a uniform ordering
on individual datasets.

\paragraph{Discussion.}
These experiments support pre-mapping alignment as a useful empirical
signal for choosing frozen encoder pairs in a method that depends on
local visual features. The encoder with the strongest measured
compatibility also yields the best average segmentation result after
fitting the projection, without changing the projection-training recipe
or downstream evaluation settings. In practice, alignment can help
prioritize candidate pairs before committing to full mapping training
and benchmark evaluation.

\subsection{Zero-Shot Image Captioning Details}
\label{sec:captioning_appendix}

\begin{figure}[t]
    \centering
    \includegraphics[width=\linewidth]{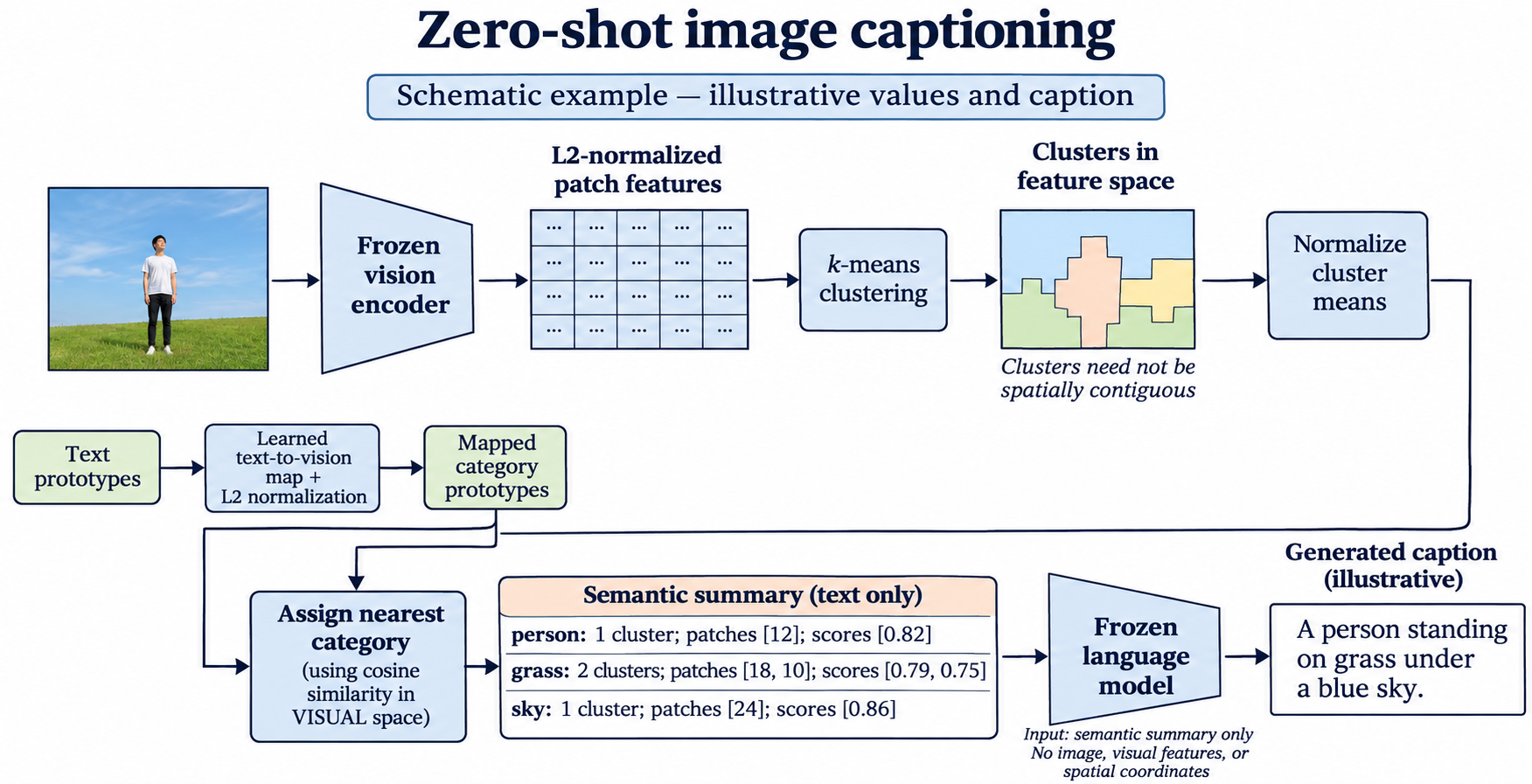}
    \caption{Zero-shot captioning through patch clustering and category assignment. A frozen language model generates a caption solely from the resulting textual semantic summary.}
    \label{fig:prototype_construction}
\end{figure}

\paragraph{Semantic summary construction.}
We extract unit-normalized spatial tokens from the frozen DINOv3
encoder and partition them into $K=32$ clusters using Euclidean
$k$-means with $10$ initializations and a fixed random seed across
all runs. Each cluster is represented by its normalized mean
feature and assigned the category with the highest cosine
similarity among the $3{,}440$ mapped textual prototypes,
following Section~\ref{sec:downstream}. Clusters assigned the same
category are merged into a single summary entry, retaining the
category label, the number of assigned clusters, each cluster's
patch count, and its matching score. Cluster multiplicity
describes the feature grouping rather than the number of
object instances.

\paragraph{Caption generation.}
We supply the textual semantic summary to the frozen
\path{Qwen/Qwen3-8B} language model, which generates a caption
without access to the image, visual embeddings, or spatial
coordinates. We use greedy decoding with a maximum of $64$
generated tokens and disable thinking mode. No caption-specific
parameters are trained.

\begin{figure}[t]
    \centering
    \includegraphics[width=\linewidth]{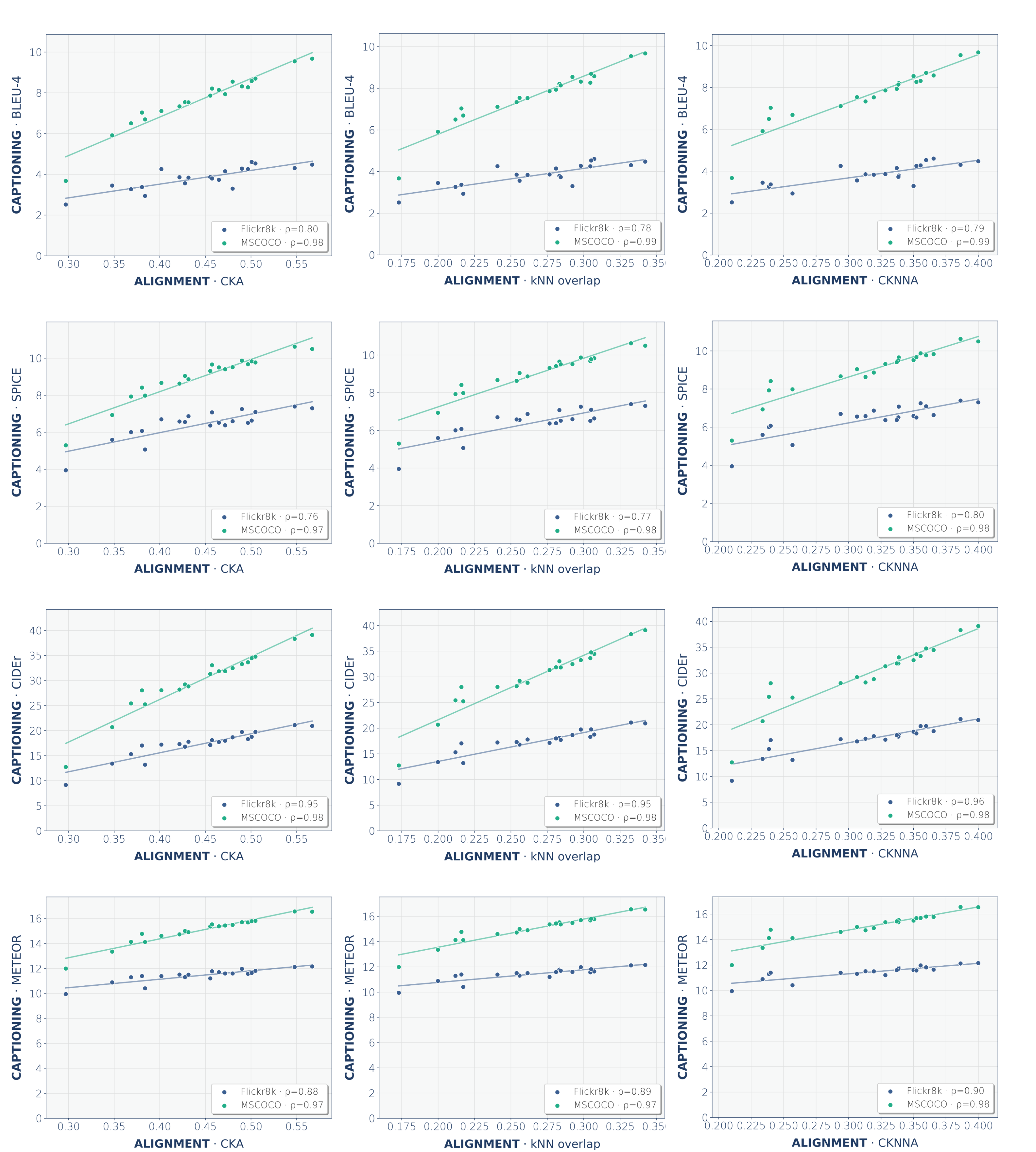}
    \caption{Intrinsic alignment and zero-shot image captioning performance on Flickr8k and MS COCO. Columns show pre-mapping linear CKA, $k$-NN overlap, and CKNNA; rows report BLEU-4, SPICE, CIDEr, and METEOR. Each point represents DINOv3 paired with a different text encoder, with the caption generator and decoding settings held fixed. Colors distinguish datasets, and lines show linear fits. Higher alignment is consistently associated with better captioning performance across both datasets and all four evaluation metrics.}
    \label{fig:align_vs_captioning_all}
\end{figure}

\paragraph{Evaluation and additional results.}
We evaluate DINOv3 paired with every text encoder listed in
Appendix~\ref{sec:text_prototype_appendix}, using all images in
the evaluation splits of Flickr8k and MS COCO. Caption quality
is measured using BLEU-4, METEOR, CIDEr, and SPICE.
Figure~\ref{fig:align_vs_captioning_all} completes the analysis
in Section~\ref{sec:captioning_results}, reporting captioning
performance against pre-mapping linear CKA, $k$-NN overlap,
and CKNNA on both datasets. Each point corresponds to a
DINOv3-text encoder pair, with the caption generator and
decoding settings held fixed across comparisons.

\end{document}